# Language diversity displays divergent patterns across the global digital divide

**Authors:**

Hannes Essfors[1]*†, Katharina Zeh[2]†, Juliane Benson[2]†, Julia Neidhardt[1], Hannes A. Fellner[3,4,5], Andreas Baumann[2,5]

**Affiliations:**

[1]Faculty of Informatics, TU Wien; Vienna, 1040, Austria.

[2]Department of German Studies, University of Vienna; Vienna, 1010, Austria.

[3]Department of Comparative Literature and Language Studies, University of Vienna; Vienna, 1010, Austria.

[4]Department of Linguistics, University of Vienna; Vienna, 1090, Austria.

[5]Research Network Data Science, University of Vienna; Vienna, 1090, Austria.

*Corresponding author. Email: hannes.essfors@tuwien.ac.at

†These authors contributed equally to this work.

**Abstract:** Linguistic diversity faces accelerating pressure, threatening the organization of human knowledge and the expression of identity. Digitalization is an emerging driver reshaping communication and language use. In this first global comparative analysis of digital and non-digital linguistic diversity, we quantify diversity and stability in both domains, modeling their worldwide distributions as a function of digitalization. Our findings reveal that linguistic diversity is far more compressed in the digital sphere than offline. While more digitalized countries exhibit smaller digital language divides, a country’s degree of digitalization is negatively associated with the stability of local language use. This highlights the need for targeted interventions to prevent the marginalization of lesser-used languages online and in the real world.

## Main Text:

Humanity’s linguistic diversity comprises roughly 7,000 languages, yet much of this diversity is under accelerating pressure. The global distribution of languages is highly uneven, and so are their chances of survival: more than half are currently classified as endangered, and projections suggest that over one fifth may lose their last native speakers by 2100 (*1-5*). Such losses would entail more than the disappearance of communication systems; they would erase distinctive repositories of historical memory, ecological knowledge, and culturally evolved ways of organizing human experience and expressing identity (*6–8*). Explaining why some language ecologies sustain diversity whereas others shift toward homogenization has therefore become a central question in understanding the future of human cultural diversity, with extant analyses focusing on diverse geographical, environmental, climatic, sociocultural, and socioeconomic factors (*2*, *9–14*). In this regard, the process of digitalization emerges as an increasingly important factor that impacts language ecologies (*15-17*).

Despite the growing importance of digital infrastructures, we still lack a quantitative global understanding of how digital linguistic diversity relates to the non-digital linguistic landscapes in which languages are used and transmitted. It remains unclear whether digital language use broadly mirrors offline, i.e., real-world, linguistic diversity, systematically compresses it into a smaller set of high-resource languages, or follows an independent geography shaped by technological and sociopolitical factors (*15-17*). Here we conduct the first global comparative analysis of digital and non-digital linguistic diversity across countries. We quantify both linguistic diversity and linguistic stability in the two domains and model their worldwide distributions as a function of digitalization alongside previously identified environmental and socio-demographic predictors of language diversity and endangerment.

## Digital linguistic landscapes are more distributionally biased than non-digital ones

To quantify linguistic diversity inside and outside the digital sphere, we compare global native-speaker distributions with distributions of Wikipedia language-edition pageviews. Native-speaker counts provide a commonly used, if imperfect, baseline for the offline demographic presence of languages (*10*, *18*, 19), whereas Wikipedia pageviews offer a globally standardized measure of large-scale written digital language visibility. Although Wikipedia captures only one segment of online activity, its open accessibility, broad international reach, and language-specific editions make it one of the few digital platforms that permit consistent cross-linguistic comparison at a worldwide scale. We therefore intersect the corresponding country-resolved datasets GlobLingDiv (*20*) and WikiLingDiv (*21*) to compare digital and non-digital linguistic landscapes.

A first comparison already reveals a pronounced asymmetry in linguistic richness, i.e., absolute number of languages: only 316 languages receive measurable Wikipedia traffic, whereas 6,997 languages are reported as having at least one native speaker worldwide. Yet simple counts understate the extent of the difference because they treat all languages as equally represented regardless of their actual share in the distribution. We therefore quantify diversity using effective numbers of languages, which weight linguistic richness by relative abundance, i.e., fractions of speakers, across increasing sensitivity to dominant languages (see Supplement S1.1; (*22*, *23*)). This allows us to compare not only how many languages are present in each domain, but also how strongly language use is concentrated within a small number of globally dominant varieties.

Accounting for relative abundance reveals that this asymmetry is far more pronounced than raw language counts alone suggest. As dominant languages receive increasing weight, effective diversity declines much more steeply in the digital than in the non-digital domain (Fig. 1A). In the limit, the global digital distribution collapses toward effectively two languages—English and all remaining languages combined—whereas the non-digital distribution still retains roughly eight effective languages. This compression is driven primarily by the extraordinary dominance of English, which accounts for 48.5% of all Wikipedia pageviews but only 4.84% of native speakers worldwide (Fig. 1C). More broadly, the 100 largest languages together comprise 99.71% of digital language visibility, compared with 80.57% in the non-digital domain. Thus, although both linguistic landscapes are uneven, the digital sphere is approximately eight times less diverse than the non-digital one when relative abundance is taken into account, and twenty-one times less diverse under raw language richness alone.

This global compression persists when diversity is examined at the level of nation-states, the scale at which language policy, educational systems, and digital infrastructure are largely organized. Although the contrast is less extreme than in the worldwide aggregate, country-level non-digital diversity ($q = 2$) still averages 3.76 effective languages (95% CI [3.05, 4.47]), compared with only 1.85 (95% CI [1.76, 1.95]) in the digital domain (Fig. S3). The reduced magnitude of this difference is driven mainly by a limited number of exceptionally multilingual countries, most notably Vanuatu and Cameroon, which strongly elevate the non-digital mean; accordingly, median diversity differs much less across domains (1.94 offline versus 1.66 digitally). Yet despite this persistent asymmetry, digital and non-digital diversity are not significantly correlated across countries ($r = -0.12$, $p = 0.10$). Their geographic concentration also differs sharply: the highest levels of offline diversity cluster predominantly in equatorial regions, whereas digitally diverse countries are concentrated in northern Eurasia (Fig. S4). Digital linguistic diversity therefore does not simply mirror the spatial distribution of offline language diversity, but follows a partially independent geographic logic shaped by distinct sociotechnical processes.

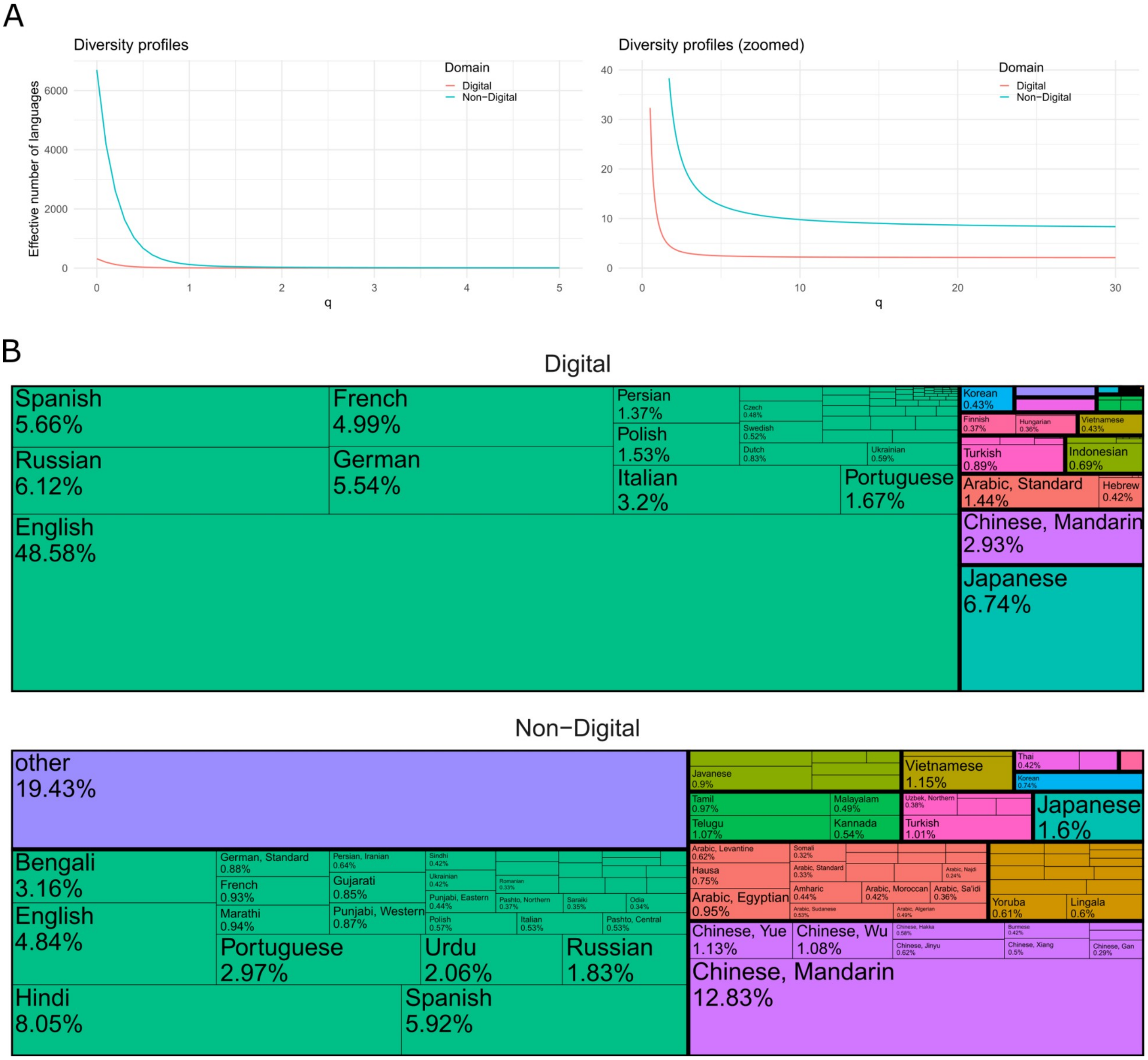

**Fig. 1. Digital language use is substantially more concentrated than non-digital language use. (A)** Panels show global diversity profiles of the non-digital (blue) and digital (red) linguistic domains, respectively, calculated as effective numbers of languages across increasing values of $q$ in the Leinster–Cobbold framework. This diversity measure weights linguistic richness by relative abundance, such that low $q$ values approximate raw language counts whereas higher $q$ values increasingly emphasize dominant languages. All languages are treated as maximally dissimilar, yielding a similarity-unweighted estimate of linguistic concentration. In both domains, effective diversity declines as dominant languages receive greater weight, but the decline is markedly steeper in the digital domain, indicating substantially stronger concentration of language use. The plot on the right-hand side zooms in on a range of up to 40 effective languages. **(B)** Visualization of the corresponding global relative abundance distributions based on native-speaker populations (non-digital, bottom) and Wikipedia language-edition pageviews (digital, top). Each rectangle represents one language, scaled by its proportional share of the total distribution; only the 100 largest languages are shown individually, with all remaining languages grouped as “other”. Colours indicate top-level Glottolog language families (*24*).

## Strongly digitized countries exhibit a smaller digital divide

Diversity measures capture how many languages are represented and how evenly they are distributed, but they do not reveal whether the same languages occupy the digital and non-digital domains. A country may therefore appear linguistically diverse in both spheres while exhibiting little overlap between its offline speaker population and its digitally visible languages. To quantify this compositional mismatch, we calculate the Jensen–Shannon distance (JSD) between the relative abundance distributions of the two domains for each country (see Supplement S1.1). Low JSD values indicate strong correspondence between offline and digital language distributions, whereas values approaching 1 indicate a pronounced digital language divide in which the languages used offline natively find little representation in digital use.

The resulting distances reveal strong continental clustering (Table S9). In Africa (mean JSD = 0.975), Oceania (0.815), and Asia (0.792), digital and non-digital language distributions show only minimal overlap, indicating that the languages most widely used offline are often scarcely represented in digital use. This mismatch aligns closely with enduring colonial and prestige-language hierarchies: across much of these regions, digital linguistic landscapes are dominated by globally resourced exogenous languages such as English, Spanish, French, and Portuguese rather than by local majority languages (Fig. S5; *25*). A related but weaker pattern is visible in North and South America, where colonial languages also dominate digitally but at the same time constitute a much larger share of the offline speaker base, resulting in lower median JSD values (0.547 and 0.487, respectively). Paraguay illustrates the persistence of the divide under asymmetric bilingualism: although approximately 89% of the population speaks Guaraní as a first language, the language accounts for only 1% of Wikipedia pageviews, whereas Spanish captures 81% of digital traffic. More broadly, such high JSD values are especially pronounced in diglossic settings, where a high-prestige language disproportionately occupies the digital sphere while lower-prestige local languages remain concentrated in offline community use (Fig. S10).

Part of this divergence likely reflects the specific digital domain captured by our proxy. Because Wikipedia pageviews primarily index written information retrieval, they are more closely aligned with formal and educational language use than with informal digital communication, where lower-prestige varieties may remain far more active through messaging, social media, or oral exchange. The observed mismatch should therefore not be interpreted as an absence of digital use per se, but as a deficit in formal digital visibility. Even under this narrower interpretation, however, the pattern raises a central unresolved question: to what extent is the digital language divide driven by technological asymmetries such as unequal language support, and to what extent does it reproduce pre-existing sociolinguistic prestige hierarchies? In India, for example, Hindi is the first language of roughly 43% of the population but accounts for only 6.4% of Wikipedia pageviews, whereas English captures 85.4% despite its far smaller native-speaker base. This discrepancy may reflect the much larger English-language digital knowledge infrastructure, the continued symbolic association of English with education and upward mobility, or—most plausibly—a combination of both. Distinguishing these language-specific mechanisms lies beyond the resolution of the present global macro-comparative analysis, but it identifies a key explanatory frontier for future work on digital linguistic inequality.

Across countries, digitalization is strongly associated with a smaller mismatch between digital and non-digital language distributions: higher levels of digitalization correspond to significantly lower JSD values (Spearman’s $\rho = -0.61$, $p < 0.001$; Fig. S9). At face value, this suggests that as digital infrastructures become more widespread, the digital sphere comes to reflect the offline linguistic ecology more closely. Part of this relationship may arise because internet users are less demographically representative in low-connectivity settings, where digital participation is concentrated among socioeconomically privileged groups. However, the association cannot be reduced to internet penetration alone. Several highly digitalized Nordic countries still display comparatively large digital divides—Sweden (0.52), Denmark (0.61), Norway (0.60), and Finland (0.49)—driven largely by the persistent dominance of English in digital use, whereas more populous European languages such as French and German show substantially smaller mismatches in France (0.35) and Germany (0.43). This suggests that the reduction of the digital language divide depends not only on connectivity itself, but also on whether locally dominant languages possess sufficient digital resources, institutional support, and sociolinguistic prestige to compete with global digital linguae francae.

One plausible interpretation is that digitalization often proceeds through an initial dependence on globally dominant *linguae francae*, which function as default gateways into digitally mediated communication (*26*). As digital infrastructures mature, dominant local languages may gradually acquire sufficient technological support, content availability, and institutional presence to reclaim part of this space, thereby reducing the mismatch between offline and digital language distributions. Yet this localization is unlikely to be uniform across language ecologies: where prestige asymmetries between global and local languages remain strong, the digital divide may persist even under high connectivity. This raises the broader question of whether the expansion of digitalization ultimately reinforces language shift toward dominant varieties or instead creates conditions under which linguistic diversity can be partially maintained.

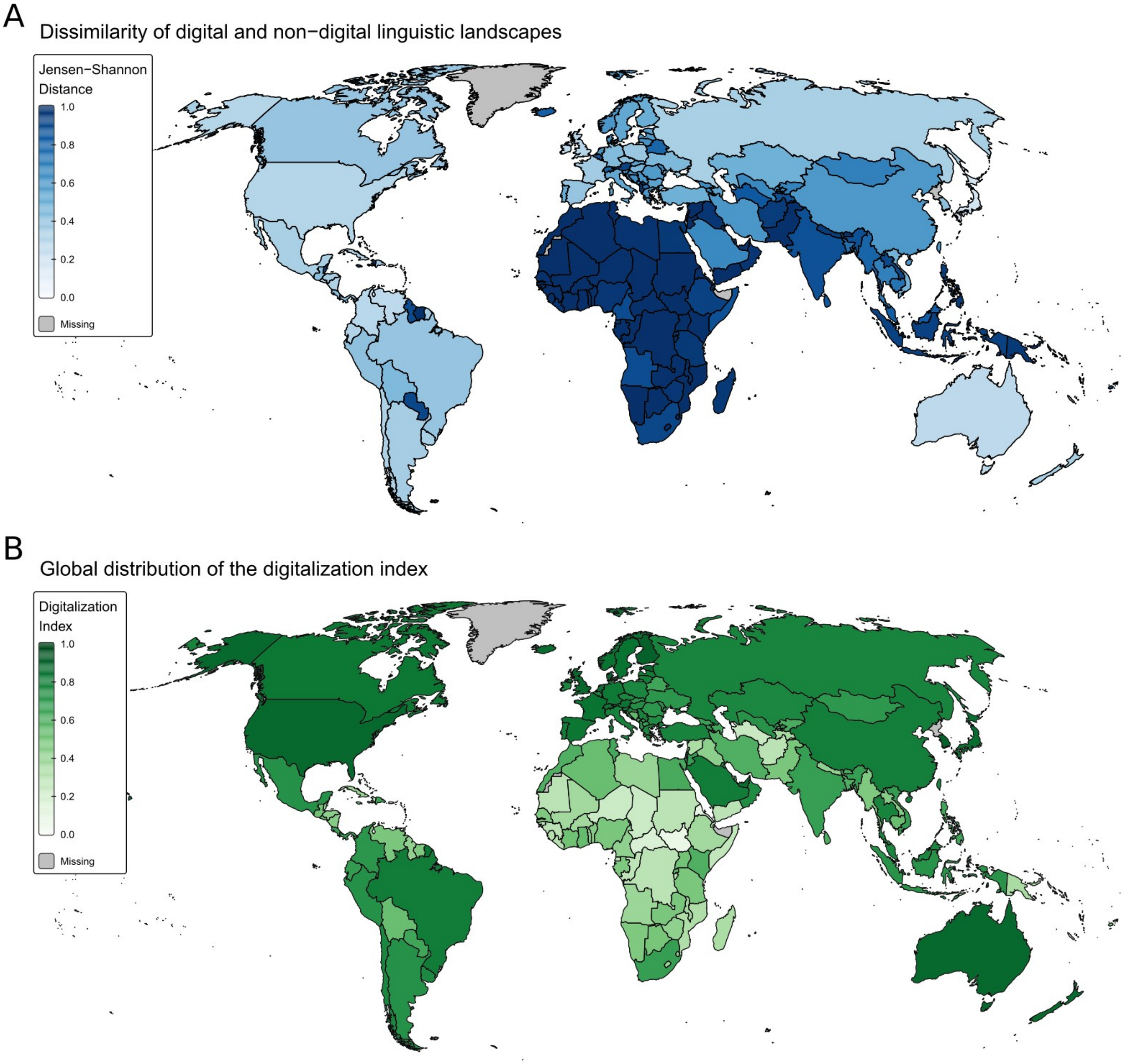

**Fig. 2. The digital language divide is greatest in weakly digitized regions and declines with increasing digitalization.** Countries are shaded according to the magnitude of the respective measures. **(A)** Dissimilarity between digital and non-digital linguistic landscapes, quantified as the square root of the Jensen–Shannon divergence between their relative abundance distributions. Low values indicate strong overlap between offline and digital language use, whereas values approaching 1 indicate a pronounced digital language divide in which the native-speaker distribution is poorly reflected online. **(B)** Composite digitalization index used in subsequent modelling. This index aggregates multiple highly correlated indicators of national digital development, including ICT infrastructure, internet inclusivity, and mobile connectivity (see Supplement S1.2).

## Digitalization correlates with distinct patterns of language diversity and stability

Because contemporary patterns of linguistic diversity reflect millennia of demographic, ecological, and cultural history, any association with digitalization—a globally pervasive phenomenon only since the late twentieth century—cannot be assumed a priori. At first glance, the temporal mismatch between these processes raises the question of whether digital transformation is recent enough to leave detectable signatures in present-day language distributions. Yet not all dimensions of linguistic diversity operate on equally slow timescales. Language endangerment is highly sensitive to contemporary sociopolitical pressures acting on intergenerational transmission and domain use, and under sustained disruption can intensify within a single generation *(4, 7, 27)*. Likewise, abundance-weighted diversity measures can respond rapidly when speakers become increasingly concentrated in a smaller number of dominant languages, even in the absence of immediate language extinction. This makes it plausible that present-day digitalization may already correlate with measurable aspects of linguistic stability and diversity.

We therefore evaluate the relationship between digitalization and linguistic persistence across several complementary dimensions. First, we distinguish between linguistic diversity and linguistic stability, the latter capturing average endangerment risk. Second, we contrast measures that treat all languages equally with measures weighted by speaker abundance, allowing us to separate the persistence of small languages from shifts in overall speaker concentration toward dominant varieties. Third, to reduce dependence on language-coding conventions, we supplement richness-based estimates with phylogenetically weighted diversity, i.e., measures of diversity that account for relatedness among languages. Finally, we compare these dimensions across both non-digital and digital domains, with digital stability indexed through the degree of language-specific technological support. Together, this framework allows us to test whether digitalization is associated primarily with the maintenance of linguistic richness, with changes in speaker concentration, or with shifts in language endangerment (see Table 1 and Supplement S1.1).

We model all country-level diversity and stability measures as a function of our composite digitalization index while controlling for previously identified macro-scale predictors of linguistic diversity, grouped broadly into environmental, developmental, migratory, and trade-related dimensions (Supplements S1.3, S2.1). To ensure that the observed associations are not artifacts of predictor collinearity or geographic clustering, we evaluate the effect of digitalization across two complementary modelling frameworks: structural equation models using latent predictor constructs, and spatial autoregressive error models that explicitly account for residual spatial dependence. Throughout, we focus on standardized beta coefficients and treat associations as robust when they converge in direction and significance across both model classes.

Across both modelling frameworks, only two outcome variables show a robust association with digitalization. First, more strongly digitalized countries tend to exhibit higher unweighted non-digital linguistic richness (SAR-E: $\beta = 0.233$, $p = 0.016$; SEM: $\beta = 0.585$, $p < 0.001$), indicating a greater total number of languages present irrespective of speaker size. Second, digitalization is negatively associated with unweighted local linguistic stability as measured by EGIDS-based RLI (SAR-E: $\beta = -0.286$, $p = 0.024$; SEM: $\beta = -0.589$, $p < 0.001$), implying that the average language in highly digitalized settings is, if anything, more locally endangered rather than less.

Taken in isolation, the positive richness effect might suggest that digitalization helps sustain small language communities by enabling communication, identity maintenance, or content production across dispersed speaker networks (*7*, *28–30*). However, this interpretation is not consistently supported by the broader metric ensemble. The association weakens once phylogenetic relatedness is incorporated and does not extend to abundance-weighted diversity measures, indicating that digitalization is not simply linked to a stronger persistence of unrelated or demographically robust minority languages. More importantly, if digital infrastructures broadly stabilized vulnerable languages, one would also expect a positive relationship with linguistic stability, whereas the only robust stability signal is negative.

These associations should be interpreted cautiously. Because our analysis is cross-sectional, it identifies present-day correlations rather than causal trajectories, and both of our principal proxies necessarily simplify real-world multilingual language use: native-speaker counts do not capture domain-specific multilingual repertoires, and Wikipedia pageviews reflect only one formal, text-based segment of digital communication. Many lower-prestige or primarily oral languages may therefore remain far more active in informal digital interaction than our metric can detect.

Even with these limitations, however, one broader pattern is clear. Traditional macroecological predictors derived from the literature on offline linguistic diversity *(2, 9, 12, 13, 31, 32)* explain digital diversity substantially less consistently than they explain non-digital diversity, indicating that digital linguistic distributions are governed by additional mechanisms not captured by conventional models of language ecology. In other words, digital linguistic diversity is not simply an online reflection of the same processes that structure offline language diversity, but a partially autonomous sociotechnical phenomenon shaped by platform infrastructures, unequal language support, prestige hierarchies, and digitally mediated communicative practices.

This has an important methodological implication. Because digital language data are often far easier to obtain at scale than offline sociolinguistic distributions, they are increasingly used as convenient proxies for linguistic diversity (*33*). Our results suggest that such practice should be treated with considerable caution: digital linguistic visibility and non-digital linguistic persistence overlap only imperfectly and appear to follow partly different explanatory logics. Clarifying how digital and real-world language use interact over time—and whether digital visibility ultimately contributes to language maintenance or accelerates language shift—therefore remains a central task for future diachronic research.

**Table 1. Countries with higher digitalization levels exhibit greater linguistic richness, while amplifying local language endangerment.** Linguistic outcome variables are grouped into digital and non-digital diversity and stability measures, and further classified according to whether they are weighted. Results are presented for both modeling frameworks—partial least squares structural equation models (PLS-SEM) and spatial autoregressive error models (SAR-E)—including standardized beta coefficients and (pseudo) $R^2$ values. Asterisks indicate statistically significant effects (‘*’: $p < 0.05$; ‘**’: $p < 0.01$; ‘***’: $p < 0.001$) and boldface marks outcome variables with converging effects across models.

| | | Weighted | Outcome variable | Beta (PLS-SEM) | $R^2$ (PLS-SEM) | Beta (SAR-E) | $R^2$ (SAR-E) |
|---|---|---|---|---|---|---|---|
| Digital | Diversity | | **Non-Digital Naive Linguistic Diversity (q = 0) (log)** | 0.585*** | 0.398 | 0.233* | 0.690 |
| | | | Non-Digital Naive Linguistic Diversity (q = 1) (log) | 0.105 | 0.332 | 0.165 | 0.506 |
| | | | Non-Digital Naive Linguistic Diversity (q = 2) (log) | 0.023 | 0.339 | 0.161 | 0.540 |
| | | ✓ | Non-Digital Phylogenetic Linguistic Diversity (q = 0) (log) | 0.535*** | 0.415 | 0.172 | 0.710 |
| | | ✓ | Non-Digital Phylogenetic Linguistic Diversity (q = 1) (log) | -0.013 | 0.267 | 0.057 | 0.492 |
| | | ✓ | Non-Digital Phylogenetic Linguistic Diversity (q = 2) (log) | -0.083 | 0.292 | 0.089 | 0.510 |
| | RLI | | Non-Digital RLI (global) | -0.112 | 0.395 | -0.156 | 0.650 |
| | | ✓ | Non-Digital RLI (global), weighted | 0.189* | 0.305 | -0.099 | 0.427 |
| | | | **Non-Digital RLI (local)** | -0.589*** | 0.335 | -0.286* | 0.459 |
| | | ✓ | Non-Digital RLI (local), weighted | 0.049 | 0.226 | -0.019 | 0.351 |
| Non-digital | Diversity | | Digital Naive Linguistic Diversity (q = 2) (log) | 0.05 | 0.109 | 0.164 | 0.509 |
| | | ✓ | Digital Phylogenetic Linguistic Diversity (q = 2) (log) | -0.067 | 0.172 | 0.223 | 0.494 |
| | RLI | | Digital RLI | -0.289** | 0.507 | -0.103 | 0.701 |
| | | ✓ | Digital RLI, weighted | 0.481*** | 0.501 | 0.098 | 0.655 |

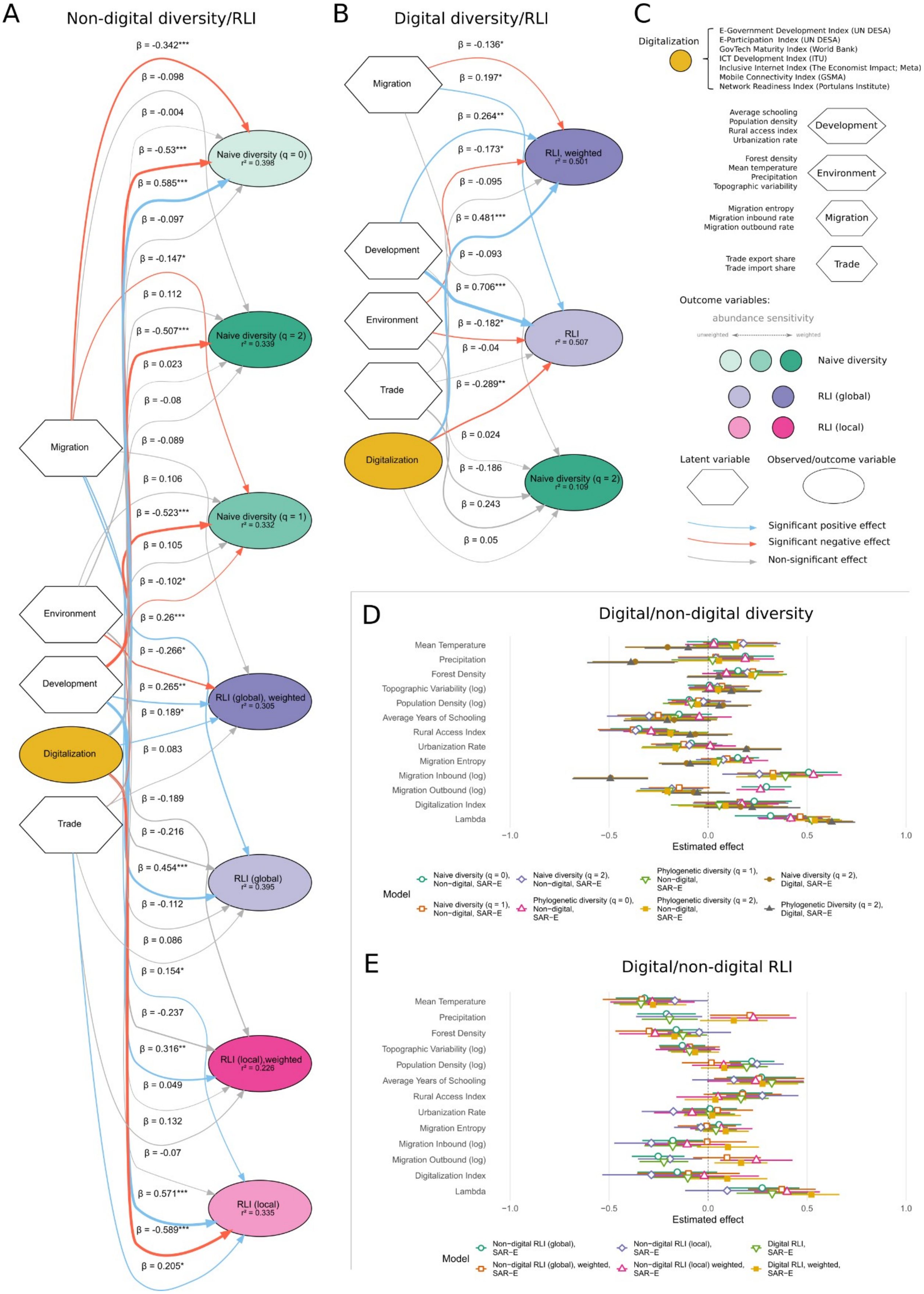

A
Non-digital diversity/RLI
β = -0.342***
β = -0.098
β = -0.004
β = -0.53***
β = 0.585***
β = -0.097
β = -0.147*
β = 0.112
β = -0.507***
β = 0.023
β = -0.08
β = -0.089
β = 0.106
β = -0.523***
β = 0.105
β = -0.102*
β = 0.26***
β = -0.266*
β = 0.265**
β = 0.189*
β = 0.083
β = -0.189
β = -0.216
β = 0.454***
β = -0.112
β = 0.086
β = 0.154*
β = -0.237
β = 0.316**
β = 0.049
β = 0.132
β = -0.07
β = 0.571***
β = -0.589***
β = 0.205*
Migration
Environment
Development
Digitalization
Trade
Naive diversity (q = 0) $r^2$ = 0.398
Naive diversity (q = 2) $r^2$ = 0.339
Naive diversity (q = 1) $r^2$ = 0.332
RLI (global), weighted $r^2$ = 0.305
RLI (global) $r^2$ = 0.395
RLI (local),weighted $r^2$ = 0.226
RLI (local) $r^2$ = 0.335
B
Digital diversity/RLI
β = -0.136*
β = 0.197*
β = 0.264**
β = -0.173*
β = -0.095
β = 0.481***
β = -0.093
β = 0.706***
β = -0.182*
β = -0.04
β = -0.289**
β = 0.024
β = -0.186
β = 0.243
β = 0.05
Migration
Development
Environment
Trade
Digitalization
RLI, weighted $r^2$ = 0.501
RLI $r^2$ = 0.507
Naive diversity (q = 2) $r^2$ = 0.109
C
Digitalization
E-Government Development Index (UN DESA)
E-Participation Index (UN DESA)
GovTech Maturity Index (World Bank)
ICT Development Index (ITU)
Inclusive Internet Index (The Economist Impact; Meta)
Mobile Connectivity Index (GSMA)
Network Readiness Index (Portulans Institute)
Average schooling
Population density
Rural access index
Urbanization rate
Development
Forest density
Mean temperature
Precipitation
Topographic variability
Environment
Migration entropy
Migration inbound rate
Migration outbound rate
Migration
Trade export share
Trade import share
Trade
Outcome variables:
abundance sensitivity
unweighted
weighted
Naive diversity
RLI (global)
RLI (local)
Latent variable
Observed/outcome variable
Significant positive effect
Significant negative effect
Non-significant effect
D
Digital/non-digital diversity
Mean Temperature
Precipitation
Forest Density
Topographic Variability (log)
Population Density (log)
Average Years of Schooling
Rural Access Index
Urbanization Rate
Migration Entropy
Migration Inbound (log)
Migration Outbound (log)
Digitalization Index
Lambda
−1.0
−0.5
0.0
0.5
1.0
Estimated effect
Model
Naive diversity (q = 0), Non−digital, SAR−E
Naive diversity (q = 1), Non−digital, SAR−E
Naive diversity (q = 2), Non−digital, SAR−E
Phylogenetic diversity (q = 0), Non−digital, SAR−E
Phylogenetic diversity (q = 1), Non−digital, SAR−E
Phylogenetic diversity (q = 2), Non−digital, SAR−E
Naive diversity (q = 2), Digital, SAR−E
Phylogenetic Diversity (q = 2), Digital, SAR−E
E
Digital/non-digital RLI
Mean Temperature
Precipitation
Forest Density
Topographic Variability (log)
Population Density (log)
Average Years of Schooling
Rural Access Index
Urbanization Rate
Migration Entropy
Migration Inbound (log)
Migration Outbound (log)
Digitalization Index
Lambda
−1.0
−0.5
0.0
0.5
1.0
Estimated effect
Model
Non−digital RLI (global), SAR−E
Non−digital RLI (global), weighted, SAR−E
Non−digital RLI (local), SAR−E
Non−digital RLI (local) weighted, SAR−E
Digital RLI, SAR−E
Digital RLI, weighted, SAR−E

**Fig. 3. Relationships between digitalization and linguistic diversity and stability outcomes across partial least squares structural equation models (PLS-SEM) and spatial autoregressive error models (SAR-E).** PLS-SEM results are shown for **(A)** non-digital diversity and stability outcomes and **(B)** digital diversity and stability outcomes, where broader macro-level environmental, developmental, migratory, and trade-related predictors are modelled as latent constructs alongside digitalization. Panel **(C)** summarizes the indicators included in each latent construct and provides the visual legend for outcome classifications, node types, and effect directions used in the PLS-SEM models. SAR-E estimates using the same macro-level predictors as individual observed variables are presented for **(D)** linguistic diversity outcomes and **(E)** linguistic stability outcomes.

## Conclusion

Our analyses show that linguistic diversity in the digital sphere is far more compressed than in the non-digital world. Although both offline and online language distributions are dominated by a relatively small number of varieties, the non-digital linguistic landscape remains between eight and twenty-one times more diverse globally, depending on the weight assigned to dominant languages. Where high- and low-prestige languages coexist, the digital domain is disproportionately occupied by the prestige variety, producing pronounced mismatches between native-speaker distributions and digital language visibility.

At the same time, digitalization does not simply homogenize language ecologies in a uniform way. More strongly digitalized countries tend to show smaller digital language divides, yet the geographic distribution of digital diversity remains only weakly coupled to offline linguistic diversity, indicating that the two domains are shaped by partly distinct mechanisms. In line with this, we found that the degree of digitalization is associated with non-digital language stability and endangerment only on a local scale, while there are no consistent effects of a country’s digitalization on the global digital support for the languages used offline in that country. Thus, the smaller digital language divide in more strongly digitalized countries might come at the cost of diminished offline language support and, consequently, increased language endangerment on a local level. Taken together, these findings suggest that digital linguistic diversity constitutes a compressed sociotechnical layer superimposed on, but not reducible to, the world’s offline language diversity.

This has consequences both methodologically and socially. Digital language data should not be treated as straightforward proxies for non-digital linguistic diversity, since online use and offline persistence capture different dimensions of language ecology and are shaped by partly distinct sociotechnical processes. More broadly, as human communication shifts to digital infrastructures, understanding which languages gain digital presence, which remain marginalized, and how digital visibility and use feeds back into long-term language vitality will be central to assessing the future of global cultural diversity. Yet the narrowing of the digital language divide *per se* should not be the sole aim of interventions. The means by which this gap closes are as critical as the outcome itself. While increasing the digital representation of marginalized languages may help, we suggest that targeted interventions—digital or not—must also sustain the real-world social, educational, and intergenerational ecologies within which languages thrive.

**Acknowledgments:** We thank Laura Grestenberger and Nathan W. Hill for providing substantial feedback on an earlier version of this manuscript. Large language models (generative AI; GPT 5.5, Mistral Medium 3.1) were used for assisting with coding and for language editing.

**Funding:**

Wiener Wissenschafts und Technologie Fund (WWTF) grant ICT23-012

The financial support provided to Julia Neidhardt by the Austrian Federal Ministry of Labour and Economy, the National Foundation for Research, Technology and Development and the Christian Doppler Research Association is gratefully acknowledged.

**Author contributions:**

Conceptualization: HE, KZ, JB, JN, HAF, AB

Methodology: HE, KZ, JB, HAF, AB

Formal analysis: HE, KZ, JB

Investigation: HE, KZ, JB

Visualization: HE, KZ, JB, AB

Funding acquisition: JN, HAF, AB

Supervision: JN, HAF, AB

Writing – original draft: HE, KZ, JB

Writing – review & editing: HE, KZ, JB, JN, HAF, AB

**Competing interests:** Authors declare that they have no competing interests.

**Data, code, and materials availability:** All data and code are available in the supplementary materials and at https://gitlab.tuwien.ac.at/digilingdiv/global_digital_language_divide_preprint. The data are sourced from multiple datasets as described in Table S10, most of which are freely available. Data retrieved from Ethnologue are under license and are replaced with placeholders.

**List of Supplementary Materials:**

Materials and Methods

Figs. S1 to S10

Tables S1 to S10

# Supplementary Materials for

# Language diversity displays divergent patterns across the global digital divide

Hannes Essfors*, Katharina Zeh, Juliane Benson, Julia Neidhardt, Hannes A. Fellner, Andreas Baumann

Corresponding author: hannes.essfors@tuwien.ac.at

## Materials and Methods

## S1. Data and measurements

All analyses and processing of data was conducted in R (34) (R Core Team, 2025). The code necessary to replicate the analysis can be found at: https://gitlab.tuwien.ac.at/digilingdiv/global_digital_language_divide

### S1.1 Linguistic Measures

#### Linguistic diversity

To quantify linguistic diversity, we relied on two datasets with language distributions disaggregated on a country-level: GlobLingDiv (*20*) and WikiLingDiv (*21*). Both datasets define languages using three-letter ISO 639-3 codes, and countries using two-letter ISO 3166, which after intersecting with the digitalization data together cover 196 countries and territories from the year 2022. While national aggregates ignore the spatial heterogeneity of both digital and non-digital linguistic landscapes (*35*), policy influencing language diversity—such as the recognition of national and minority languages—is primarily dictated at the national level(36, 37). Certainly, languages do not exist in a vacuum, but are embedded in a multilingual context creating parts of its language ecology (*25*), which arguably is shaped by political borders. Therefore, and especially given the influence of language ideologies such as one nation, one language on linguistic landscapes (*38*), we consider it pivotal to view language diversity at the spatial resolution of nation-states

The language distributions of GlobLingDiv are based on the relative abundance of L1-speakers as is commonly used to quantify linguistic diversity (*39–43*), which we employed to represent language use in the non-digital domain. The language distributions in WikiLingDiv are based on Wikipedia pageviews, which we consider a fairly consistent and globally comparable proxy for the attention given to languages digitally. While multiple aspects of digital linguistic diversity exist (*26*), we limited our analysis to user activity specified by language consumption proxied by Wikipedia page views. Wikipedia is the 7th most widely used website globally (*44*), and represents in many regards the borderless open space created and maintained by its users to share information that the internet set out to be (*45*, *46*), lending itself well as a proxy for the digital domain. In the initial stages of analysis, we considered an operationalization of language production based on geo-tagged tweets, since this has previously been suggested in the literature (*18*, *35*, *47–50*). We identified the UNT-geotweet archive (*51*) as an openly accessible source of such data that is temporally synchronized with our other datasets. However, our exploratory analyses suggested a severe scarcity of geotagged tweets for a majority of countries in the dataset, which would be detrimental to our analysis. Furthermore, the language labels derived from the UNT-Geotweet archive are based on the language identification algorithm of Twitter/X, which has been shown to be limited in its coverage and prone to misclassification of low-resource languages (*52*). Since such misclassification errors risk severely inflating measures of diversity, we deemed the dataset too unreliable for the purpose of our analysis.

In both the digital and non-digital domains, we derived measures of diversity according to the Leinster-Cobbold diversity framework (*22*), defining linguistic diversity in each country as the effective number of completely dissimilar and equally abundant languages (*43*). For example, if a single language makes up 99% of a distribution, the effective number of languages will be approximately 1. The actual value, however, depends on how heavily the influence of dominant languages are weighted, commonly denoted q (*23*). For very small qs, the effective number of languages approaches the total number of languages, while for very large qs, the effective number approaches the inverse proportion of the most dominant language. Thus, both the relative abundance of languages in the respective domain and the dominance structure of their distributions can be accounted for by plotting the effective number of languages as a function of q.

Then, given a relative abundance distribution of languages $p$, a dominance-sensitivity parameter $q$, a similarity matrix $Z$, and a richness $R$, we formally define diversity as

$$^{q}D^{Z}(p) = \left(\sum_{i}^{R} p_i (Z p_i)_i^{q-1}\right)^{\frac{1}{1-q}}, \; q \geq 0, \; q \neq 1$$

where

$$(Zp)_i = \sum_{j}^{R} (Z_{ij} * p_i).$$

While a potentially infinite number of point estimates can be derived in such frameworks—depending on the selected value for the dominance-sensitivity parameter $q$, and similarity matrix $Z$—we restrict the country analysis to three points of views on how dominant languages influence diversity in the non-digital domain: $q = 0$, i.e., no influence, $q = 1$, balanced influence, and $q = 2$, somewhat increased influence. In the digital domain, we restricted our analysis to $q = 2$ as a strategy to protect against inflated diversity due to non-human activity (*21*). For similar reasons, we excluded any countries with fewer than 100,000 page views (British Indian Ocean Territory, Saint Helena, North Korea, Niue, Western Sahara).

We calculated a naive diversity, modelling all languages as completely dissimilar, i.e., we assume that the predefined ISO-codes sufficiently partition linguistic varieties into languages and the underlying data sources correctly assign speakers to the respective languages. Formally, this corresponds to setting $Z = \mathrm{I}$, i.e., the identity matrix. However, since differentiating between dialect and language is notoriously difficult, we also calculated a non-naive version of each diversity measure accounting for phylogenetic-relatedness using tree-topology similarity (*53*), such that any two languages belonging to different families are modelled as completely dissimilar, with similarity increasing the closer two languages are positioned within their linguistic tree. While there is no accepted global phylogeny of languages, we employ the widely used expert based classifications of Glottolog 5.2 (*24*). Let the languages $A$ and $B$ each be represented by its respective set of parent-child classificatory nodes going from the tree-root to the leaf, denoted $a$ and $b$. The tree-topology similarity of $A$ and $B$ is then given by the jaccard similarity of $A$ and $B$, such that

$$S(A, B) = \frac{a \cap b}{a \cup b}.$$

Since two languages from different families have a similarity of 0, the phylogenetically weighted measures correspond to the effective number of equally abundant and unrelated languages given a certain $q$ in the Leinster-Cobbold framework. These non-naive measures allow us to partially control for the role of genealogical inheritance—which together with geography is a known determinant in shaping linguistic diversity (*9*, *13*, *54*)—by making sure relationships inferred by our models are not artefacts of overcounting closely related languages.

## Linguistic stability - Red List Index (RLI)

Since speaker population sizes only to a certain extent predict language vitality (*2*), we also calculated explicit measures of linguistic stability using the Expanded Graded Intergenerational Disruption Scale (EGIDS) to indicate non-digital vitality, i.e., extent of intergenerational transmission (*55*), and Digital Language Support (DLS) scores for digital language vitality (*17*), i.e., availability of digital content and tools. For each country, we derived six measures of stability based on the IUCN Red List Indicator (RLI) framework (*56*, *57*). Two measures were derived using global EGIDS, one unweighted, and one weighted; two measures based on local EGIDS, assessing the threat level in that country specifically (weighted and unweighted); and two based on DLS, weighted and unweighted. While DLS ranges from 0 to 1, with 1 indicating maximal digital support and 0 indicating no digital support, EGIDS is defined on a discrete scale from 1 (national language) to 10 (extinct) with two cases of intermediate levels: 6a/6b (vigorous/threatened) and 8a/8b (moribund/nearly extinct). We therefore split the levels and min-max normalized the resulting scale to yield an index such that minimum threat-level equals 0 and maximum equals 1. To match the DLS with larger values indicating more stability or support, we derived the complement by subtracting from 1. For local EGIDS, languages can also be defined as unestablished if they, e.g., are only used by migrant workers. In such cases, we mapped the language to level 7 (shifting) in EGIDS, before transforming the score as described above. Thus, our weighted measure of linguistic stability $RLI$ becomes

$$RLI = \sum_{l \in L} (p_l * s_l),$$

where, $L$ is the set of languages in a given country, $p_l$ is the proportion of L1-speakers of language $l$, and $s_l$ the DLS (digital) or transformed EGIDS (non-digital) of languages $l$. All weightings were based on the proportion of L1-speakers and thus reflect the relative abundance of threatened languages, and subsequently, the unweighted version of each measure was given by substituting $p_l$ for $\frac{1}{R}$, where $R$ is the richness, i.e., the total number of languages. Hence, an RLI of 1 indicates that all languages are national languages, or have maximal digital support, while an RLI of 0 indicates that all languages are nearly extinct or have no digital support. As a result, our measures quantify the expected endangerment level of a language sampled at random, giving all languages a uniform sampling probability in the unweighted case, while adjusting the probability of a language being sampled proportionally to its relative abundance in the speaker population.

## Country comparisons and global patterns

To compare the digital and non-digital linguistic landscapes of each country, we derived a discrete probability distribution for each country and domain, corresponding to the probability of sampling the respective languages at random from our data. In the non-digital domain, the sampling outcome corresponds to an L1-speaker and in the digital to a Wikipedia pageview. For each country, we aligned the probability distributions and calculated the square root of the Jensen-Shannon divergence (*58*), yielding $JSD$, a dissimilarity measure previously used in corpus linguistics and ecology (*59*, *60*) equaling 0 if the probability distributions are identical, i.e., all languages are used to the same extent relative to one another in both the digital and non-digital domain, and 1 if the probability distributions are disjoint. Let $p$ and $q$ be the relative abundance distributions representing the linguistic landscapes of the digital and non-digital domain in country $C$, and $M$ be the mixture distribution of $p$ and $q$ such that

$$M = \frac{1}{2}(p + q).$$

Then, our formal measure of dissimilarity between the domains is given by

$$JSD(C) = \frac{1}{2} * \sum_{l \in L} (p_i * log_2(\frac{p_l}{M_l}) + q_l * log_2(\frac{q_l}{M_l})),$$

where $p_i$ and $q_i$ are the relative abundances of language $l$ in the respective domains, and $L$ is the set of languages present in $C$ across both domains. As such, this measure quantifies the distance between the domains, but does not disclose which is more diverse. For that reason, we employed the diversity measures described previously and calculated the log2-ratio between the measured diversity of the domains for a given $q$, such that if the digital domain is twice as diverse as the non-digital, the measures yields 1; if the non-digital domain is twice as diverse as the digital, the measures yields -1. To find global patterns, we plotted the derived measures as choroplethmaps using the rnaturalearth (*61*) and tmap packages (*62*), and by using a continuous colour gradient proportional to the magnitude of the measures, we visually identified spatial clustering.

## S1.2 Digitalization

As a measure of digitalization, we employed established country-level indices capturing different dimensions of digitalization, such as digital infrastructure, access, and governance. These indices were selected based on their global coverage and relevance to digitalization and include the Network Readiness Index, the Mobile Connectivity Index, the ICT Development Index, the GovTech Maturity Index, the E-participation Index, the E-government Index, and the Inclusive Internet Index. We derived a composite measure of digitalization by averaging across their standardized coefficients for the year 2022 to maximize coverage.

## S1.3 Covariates

To account for potential confounding factors, we included several additional variables alongside digitalization as predictors of linguistic diversity and endangerment, capturing socio-economic conditions, environmental factors, connectivity, and population dynamics. These variables were selected based on their theoretical relevance to linguistic diversity and their consistent use in previous research. A complete list of all variables is provided in Table 1.

Rural access was included as a proxy for infrastructure and connectivity, given its established relevance in earlier studies (*2*). Population density, topographic variability, and urbanization were included to capture patterns of spatial concentration and isolation, which are known to shape linguistic diversity through their effects on interaction and separation (*13*).

Average years of schooling was included as an indicator of socio-economic development, as prior research has shown that higher levels of education are associated with increased language endangerment, likely due to the dominance of national or global languages in formal education systems (*2*).

Climatic variables, specifically mean annual temperature and precipitation, were included because of their documented influence on linguistic diversity patterns (*13*). Forest cover was also included, as an ecological condition. Particularly dense forest environments have been linked to higher levels of linguistic diversification (*6*).

To account for population movements, we included immigration flows and derived a migration entropy measure capturing the diversity of migrant origins (*12*, *31*). Migration entropy in each country was operationalized as the Shannon entropy of the migration stock differentiated by citizenship according to data from the United Nations. Let $P$ be a vector representing the discrete probability distribution of citizenships across the migration stock of country C, then the Migration entropy of C is given by the equation

$$- \sum_{I \in P} \left( p_I \times \log(p_I) \right),$$

where $p_I$ is the relative frequency of citizenships belonging to country $I$ in the migration stock of C. As such, higher values indicate a more diverse migration stock with regards to foreign citizenship and thus more evenly distributed migration patterns, while lower values reflect migration flows concentrated into a few source countries. Trade was included as an additional measure of external exchange and contact, operationalized as total imports and exports (*6*).

All variables refer to the year 2022, except for migration-related measures, which were only available for 2020. The variables were merged with all diversity and endangerment measures, resulting in a dataset covering 180 countries after excluding countries with missing values on one or more variables.

We constructed standardized variables by computing ratios to ensure comparability across countries, including forest share as forest area divided by total country area, migration inflow and outflow rates as inbound and outbound migration divided by total population, and trade import and export shares as imports and exports divided by total GDP.

Although PLS-SEM does not require normally distributed data due to its variance-based estimation approach(*63*, *64*), we assessed the distributional properties of the variables prior to analysis using Q–Q plots to evaluate deviations from normality. Variables exhibiting strong positive skewness were log-transformed to reduce the influence of extreme values and improve distributional symmetry, following standard data preprocessing practices (*65*). In addition, the temperature variable was transformed using the inverse hyperbolic sine (asinh) transformation to accommodate negative values while achieving a similar variance-stabilizing effect to logarithmic scaling. Variables expressed as shares and rates were not subjected to formal normality assessment, as these bounded constructs are not expected to exhibit normal distributions due to their functional form (*66*) .

## S2. Structural equation modeling

Drawing on previous studies of linguistic diversity (*2*, *9*, *12*, *13*, *31*, *32*), we identified the mechanistically relevant variables described in S1.3 as broadly falling into four groups: environment, development, migration, and trade, that are necessary to control for in our models. Apart from going beyond single-factor correlation, Gavin et al. identified some further methodological considerations for studying patterns of linguistic diversity, in particular multicollinearity among predictors and spatial autocorrelation (*9*). We address this by employing an ensemble of modelling methods, an approach similar to that of Josserand et al. and Dediu (*67*, *68*). First, we employ structural equation modelling (SEM), specifically Partial Least Squares Structural Equation Modeling (PLS-SEM), to analyse how digitalization relates to digital and non-digital linguistic diversity and language endangerment, using the seminr package (*69*). . We selected this approach because our model relies on formative constructs and is based on a relatively small sample. Apart from allowing us to represent theoretically derived constructs, Structural Equation Modeling (SEM) reduces concerns about multicollinearity(*70*).This is particularly relevant in our case, as several variables, especially the measures of linguistic diversity and language endangerment, are highly intercorrelated. PLS-SEM, in particular, is well suited for modeling formative constructs and provides stable estimates under limited data conditions (71).

### S2.1 Measurement model specification

We specified four formative country-level constructs, specifically trade, migration, development, and environment, by grouping variables that capture closely related aspects of the same underlying structural domain. In contrast to reflective constructs, where indicators are assumed to be manifestations of an underlying latent factor, formative constructs are defined by their indicators. This means that changes in the indicators alter the meaning of the construct itself rather than reflecting changes in a pre-existing latent variable (*64*, *71*).

This specification is appropriate for our context because each construct is composed of distinct but conceptually related components that jointly define the broader domain, rather than being caused by a single underlying factor.

The trade construct combines import and export shares because both reflect two directions of the same underlying exposure to international economic exchange. Rather than representing separate mechanisms, they jointly describe the intensity and balance of a country’s integration into global trade networks (*72*).

The migration construct brings together inflows, outflows, and the entropy of origin countries because these measures jointly describe the structure of population mobility. They capture different facets of the same process—movement and redistribution of people—differing only in directionality and dispersion rather than in substantive domain (*73*).

The development construct groups indicators of education (average years of schooling), infrastructure (rural access), and settlement structure (urbanization rate, population density) because they jointly reflect the broader socio-economic organization of a country. These dimensions co-vary as expressions of general development conditions rather than representing independent underlying processes (*74*)

The environment construct combines climatic (precipitation, temperature) and geographic variables (topographic variability, forest density) because they jointly characterize the physical constraints shaping human settlement patterns. Although they capture different environmental dimensions, they operate together as components of a shared ecological context rather than distinct explanatory domains (9).

We also considered including GDP per capita and country area as potential indicators within the formative constructs. GDP per capita was considered for inclusion in the development construct; however, it was ultimately excluded due to substantial conceptual overlap with both the development and trade dimensions. Country area was considered as a potential indicator of the environmental construct but was excluded because it is already implicitly embedded in population density and forest density. In formative PLS-SEM, such mathematical dependence between indicators is inappropriate, as it introduces redundancy and violates the assumption that indicators contribute distinct components to the construct (*64*).

Overall, our grouping approach ensures that each construct reflects a coherent structural condition while preserving the distinct roles of different country-level domains within the model.

## S2.2 Measurement model evaluation

While PLS-SEM is relatively robust to multicollinearity at the structural level, formative measurement still requires the assessment of collinearity among indicators within each construct to ensure that they provide distinct information. We evaluated indicator collinearity for all formative constructs using variance inflation factors (VIF). All VIF values are well below the commonly recommended threshold of 5 (*64*), indicating that multicollinearity is not a concern for the estimation of formative indicator weights (Table S2).

We further assessed the contribution of each indicator to its respective formative construct by examining outer weights obtained from the bootstrapped PLS SEM estimation (*64*), based on 2,000 resamples. The results show a heterogeneous pattern of indicator relevance across constructs (Table S2). Within the migration construct, all indicators contribute significantly, with particularly strong effects for migration outflows and migration entropy. The development construct is also well defined, with rural access and average schooling emerging as the strongest contributors. In contrast, several indicators within the trade and environmental constructs do not reach statistical significance, indicating weaker empirical differentiation among some of their components in the present sample.

Importantly, in formative measurement models, indicators are not required to be statistically significant to remain part of the construct, as constructs are defined by the joint contribution of all theoretically relevant components rather than by a single underlying latent factor (*64*). Accordingly, all indicators were retained based on their theoretical relevance and their role in jointly capturing distinct dimensions of each broader structural domain.

We additionally examined outer loadings as a measure of the absolute association between each indicator and its respective formative construct (Table S3). In contrast to outer weights, loadings do not determine construct formation in formative models but provide complementary information on how strongly each indicator is related to the overall construct (*71*).

The results largely mirror the pattern observed for the outer weights. Indicators within the migration and development constructs show generally strong loadings, particularly for migration outflows, migration entropy, rural access, and average schooling. In contrast, several indicators in the trade and environmental constructs exhibit comparatively weak or non-significant loadings, especially topographic variability and precipitation. These patterns suggest that while some constructs are strongly and consistently reflected by their indicators, others capture more heterogeneous dimensions of their underlying domain.

### S2.3 Structural model

We estimated two sets of structural equation models using bootstrapping with 2,000 resamples (*64*, *71*). Across all models, the set of predictors was identical and included one observed variable (digitalization) and four formative latent constructs (trade, migration, development, and environment).

The non-digital model included the following set of linguistic diversity and endangerment outcome variables: non-digital richness, non-digital exponent Shannon diversity, non-digital inverse Simpson diversity, non-digital RLI weighted local, non-digital RLI local, non-digital RLI weighted global, non-digital RLI global, digital inverse Simpson diversity, digital RLI weighted, and digital RLI.

The digital model was restricted to digital linguistic outcomes: digital inverse Simpson diversity, digital RLI weighted, and digital RLI.

Model estimation results include path coefficients ($\beta$), 95% bootstrap confidence intervals (2.5–97.5%), and $R^2$ values for the linguistic outcome variables. Statistical significance was assessed based on whether the confidence interval included zero, with effects considered significant when zero was not contained within the interval. Results are reported in Table S4.

### S2.4 Phylogenetic diversity models

To control for phylogenetic relatedness, we estimated two additional SEMs using similarity-aware diversity measures to assess the robustness of the conclusions drawn from models based on naïve diversity and endangerment measures. We used the same predictors as in the main models and, as in the non-phylogenetic models, distinguished between a model with non-digital and one with digital outcome variables.

The non-digital model included non-digital q0, q1, and q2, whereas the digital model included their digital counterparts. Model estimation followed the same procedure as in the main models, yielding path coefficients ($\beta$), 95% bootstrap confidence intervals (2.5–97.5%), and $R^2$ values for the phylogenetic linguistic outcome variables.

## S 4 Spatial autoregression

Since previous studies have shown that spatial autocorrelation, the tendency of geographically proximate data points to exhibit covariance, confounds association between language diversity and other spatially dependent variables such as biodiversity (*9*, *13*, *75*), we supplement our main analysis with a spatial regression analysis as a robustness check, assuring the conclusion from the main analysis remain consistent when explicitly accounting for spatial non-independence. We employ the data configuration from the SEM analysis, accounting for the same variables and datapoints (S.1.2 and S.1.3**)**, while log transforming variables exhibiting signs of skewness. All analyses were conducted using R (version 4.5.2). We used the country level polygons from the ‘rnaturalearth’ package (*61*) and calculated the centroid-coordinates of each country in WGS84 using the ‘sf’ package (*76*), which we use as a point of reference to calculate geographical distances between our datapoints. Since our dataset contains islands, we used a k-nearest neighbour approach using great-circle distance and row standardization to define our spatial-weight matrix, so as to avoid any observational units lacking neighbours. To find an appropriate k for our analysis, we iteratively evaluated the fit of univariate OLS regression models where each outcome variable was regressed on its spatial lag for increasing values of k. We used the Akaike Information

Criterion (AIC) to evaluate the fit of each model and selected the k that minimizes the sum of AIC across all models (*77*), which for our data was suggested to be k = 4 (Figure S1).

First, we specified a full baseline OLS regression model with the sole purpose of examining multicollinearity between all predictors, as has been suggested by Gavin et al. to be necessary to account for (*9*). We assessed multicollinearity by means of the variance inflation factor (VIF), finding substantial signs of multicollinearity for Trade Import (VIF = 19.0), Trade export (VIF = 16.2) , GDP per capita (VIF = 7.8) and Digitalization (VIF = 7.3). While trade could be argued to conceptually be associated with linguistic diversity, since increased trade facilitates contact and development of lingua francas, there is reason to assume an opposite direction of causality: a number of studies have found that linguistic similarity promotes trade (*78–81*). While GDP per capita is a very broad indicator of development, our inclusion of more specified indicators (schooling, urbanization rate, rural access, urbanization rate and migration) through which a potential effect on linguistic diversity would act, motivates us to exclude it from the analysis to effectively solve the problem of multicolinearity (Digitalization VIF = 5.2).

Since the spatial autocorrelation observed mostly should be a result of shared historical processes and events such as colonization, large scale trade, migration, etc., rather than a spill over effect—a country does not primarily to tend be linguistically diverse as a direct result of its neighbours being linguistically diverse, but rather because both countries have been shaped by the same geographical processes; we employ a simultaneous autoregressive error model (SAR-E) (*82*). Hence, we assume that the spatial dependence is shared across all variables and model the dependency in the error term explicitly. Formally, the model we are estimating is

$$Y = \beta X + u, \; u = \lambda W u + e,$$

where $Y$ is the outcome variable, i.e. linguistic diversity or stability, $X$ the matrix of predictor variables, $\beta$ the corresponding coefficients to be estimated, $u$ is the spatially dependent error, specified by the spatial-weight matrix $W$ and the to be estimated spatial autoregression coefficient $\lambda$, while $e$ is the spatially independent error term.

For each outcome variable, we first estimated a regular OLS regression model and tested for spatial autocorrelation using Moran’s I (*83*). We then fit the SAR-E using errorsarlm() from the “spatialreg” package (*76*) while evaluating it against the OLS using AIC, and by performing a further test for autocorrelation on the residuals of the SAR-E to assure that no spatial autocorrelation remained. The model evaluation and the inferred $\beta$-coefficients using can be found in Fig. S2, Table S7. and Table S8.

# Materials and Methods

| Index | Indicators | Countries | Source |
| --- | --- | --- | --- |
| E-Government Development Index (EGDI) | 174 | 193 | UN |
| E-Participation Index (EPI) | 58 | 193 | UN |
| GovTech Maturity Index (GTMI) | 48 | 198 | World Bank |
| ICT Development Index (IDI) | 10 | 170 | ITU |
| Inclusive Internet Index (3i) | 62 | 100 | The Economist Impact; Meta |
| Mobile Connectivity Index (MCI) | 32 | 173 | GSMA |
| Network Readiness Index (NRI) | 58 | 134 | WEF, Portulans Institute |

**Table S1.** A summary table showing digitalization indices, including their coverage and sources, used to compute a composite measure of digitalization for the year 2022.

| **Indicator** | **Construct** | **Outer weight** | **p-value** | **VIF** |
| --- | --- | --- | --- | --- |
| migration_in_rate | Migration | 0.377 | 0.014 | 1.047 |
| migration_out_rate | Migration | 0.826 | 0.006 | 1.026 |
| migration_entropy | Migration | 0.536 | 0.008 | 1.05 |
| trade_export_share | Trade | -1.303 | 0.271 | 3.192 |
| trade_import_share | Trade | 1.764 | 0.193 | 3.192 |
| forest_density | Environment | 0.556 | 0.055 | 1.759 |
| topographic_var_log | Environment | 0.203 | 0.374 | 1.048 |
| precipitation_log | Environment | -0.318 | 0.236 | 1.759 |
| mean_temperature_asinh | Environment | 0.892 | 0.035 | 1.048 |
| urbanization_rate | Development | -0.121 | 0.306 | 1.514 |
| rural_access_index | Development | 0.489 | 0 | 2.043 |
| population_density_log | Development | 0.109 | 0.334 | 1.268 |
| average_schooling | Development | 0.658 | 0 | 2.062 |

**Table S2** presents indicator-level assessment results for formative constructs, reporting variance inflation factors (VIF), bootstrapped outer weights, and corresponding p-values for all indicators in the models.

| **Indicator** | **Construct** | **Outer loading** | **p-value** |
| --- | --- | --- | --- |
| migration_in_rate | Migration | 0.381 | 0.011 |
| migration_out_rate | Migration | 0.712 | 0.012 |
| migration_entropy | Migration | 0.5 | 0.018 |
| trade_export_share | Trade | 0.158 | 0.562 |
| trade_import_share | Trade | 0.684 | 0.103 |
| forest_density | Environment | 0.419 | 0.047 |
| topographic_var_log | Environment | 0.02 | 0.859 |
| precipitation_log | Environment | 0.082 | 0.575 |
| mean_temperature_asinh | Environment | 0.885 | 0.039 |
| urbanization_rate | Development | 0.44 | 0.002 |
| rural_access_index | Development | 0.884 | 0 |
| population_density_log | Development | 0.3 | 0.006 |
| average_schooling | Development | 0.894 | 0 |

**Table S3.** Outer loadings and corresponding p-values for all indicators across formative constructs, capturing the absolute association between each indicator and its respective construct.

| **Outcome** | **Predictor** | **Beta** | **2.5%CI** | **97.5%CI** | **R2** |
| --- | --- | --- | --- | --- | --- |
| Non-Digital RLI (global) | Development | 0.454** | 0.170 | 0.642 | 0.395 |
| Non-Digital RLI (global) | Digitalization | -0.112 | -0.339 | 0.203 | 0.395 |
| Non-Digital RLI (global) | Environment | -0.216 | -0.459 | 0.090 | 0.395 |
| Non-Digital RLI (global) | Migration | 0.26** | 0.125 | 0.402 | 0.395 |
| Non-Digital RLI (global) | Trade | 0.086 | -0.035 | 0.244 | 0.395 |
| Non-Digital RLI (local) | Development | 0.571*** | 0.254 | 0.726 | 0.335 |
| **Non-Digital RLI (local)** | **Digitalization** | **-0.589***** | **-0.768** | **-0.311** | **0.335** |
| Non-Digital RLI (local) | Environment | -0.07 | -0.311 | 0.144 | 0.335 |
| Non-Digital RLI (local) | Migration | 0.154 | -0.017 | 0.328 | 0.335 |
| Non-Digital RLI (local) | Trade | 0.205 | -0.004 | 0.342 | 0.335 |
| Non-Digital RLI (global), weighted | Development | 0.265* | 0.037 | 0.470 | 0.305 |
| **Non-Digital RLI (global), weighted** | **Digitalization** | **0.189*** | **0.004** | **0.398** | **0.305** |
| Non-Digital RLI (global), weighted | Environment | -0.266 | -0.385 | 0.238 | 0.305 |
| Non-Digital RLI (global), weighted | Migration | -0.089 | -0.229 | 0.078 | 0.305 |
| Non-Digital RLI (global), weighted | Trade | 0.083 | -0.048 | 0.218 | 0.305 |
| Non-Digital RLI (local), weighted | Development | 0.316* | 0.080 | 0.518 | 0.226 |
| Non-Digital RLI (local), weighted | Digitalization | 0.049 | -0.147 | 0.274 | 0.226 |
| Non-Digital RLI (local), weighted | Environment | -0.237 | -0.412 | 0.318 | 0.226 |
| Non-Digital RLI (local), weighted | Migration | -0.189 | -0.386 | 0.073 | 0.226 |
| Non-Digital RLI (local), weighted | Trade | 0.132 | -0.063 | 0.274 | 0.226 |
| Non-Digital Naive Linguistic Diversity (q = 1) | Development | -0.523*** | -0.748 | -0.303 | 0.332 |
| Non-Digital Naive Linguistic Diversity (q = 1) | Digitalization | 0.105 | -0.090 | 0.319 | 0.332 |
| Non-Digital Naive | Environment | 0.106 | -0.074 | 0.262 | 0.332 |
| Linguistic Diversity (q = 1) | | | | | |
| Non-Digital Naive Linguistic Diversity (q = 1) | Migration | -0.147* | -0.278 | -0.004 | 0.332 |
| Non-Digital Naive Linguistic Diversity (q = 1) | Trade | -0.102 | -0.210 | 0.032 | 0.332 |
| Non-Digital Naive Linguistic Diversity (q = 2) | Development | -0.507*** | -0.724 | -0.298 | 0.339 |
| Non-Digital Naive Linguistic Diversity (q = 2) | Digitalization | 0.023 | -0.160 | 0.230 | 0.339 |
| Non-Digital Naive Linguistic Diversity (q = 2) | Environment | 0.112 | -0.113 | 0.254 | 0.339 |
| Non-Digital Naive Linguistic Diversity (q = 2) | Migration | -0.098 | -0.232 | 0.044 | 0.339 |
| Non-Digital Naive Linguistic Diversity (q = 2) | Trade | -0.08 | -0.187 | 0.047 | 0.339 |
| Non-Digital Naive Linguistic Diversity (q = 0) | Development | -0.53*** | -0.733 | -0.212 | 0.398 |
| **Non-Digital Naive Linguistic Diversity (q = 0)** | **Digitalization** | **0.585***** | **0.291** | **0.809** | **0.398** |
| Non-Digital Naive Linguistic Diversity (q = 0) | Environment | -0.004 | -0.233 | 0.279 | 0.398 |
| Non-Digital Naive Linguistic Diversity (q = 0) | Migration | -0.342** | -0.460 | -0.213 | 0.398 |
| Non-Digital Naive Linguistic Diversity (q = 0) | Trade | -0.097 | -0.307 | 0.028 | 0.398 |

**Table S4.** provides PLS-SEM results for non-digital outcome variables, reporting standardized path coefficients ($\beta$), 95% bootstrap confidence intervals, and $R^2$ values. Significant effects of digitalization are highlighted (boldface).

| | | | | | |
|---|---|---|---|---|---|
| Digital RLI | Development | 0.706*** | 0.479 | 0.876 | 0.507 |
| **Digital RLI** | **Digitalization** | **-0.289**** | **-0.478** | **-0.087** | **0.507** |
| Digital RLI | Environment | -0.182 | -0.375 | -0.001 | 0.507 |
| Digital RLI | Migration | 0.197* | 0.041 | 0.377 | 0.507 |
| Digital RLI | Trade | -0.04 | -0.109 | 0.185 | 0.507 |
| Digital RLI, weighted | Development | 0.264** | 0.085 | 0.483 | 0.501 |
| **Digital RLI, weighted** | **Digitalization** | **0.481***** | **0.252** | **0.635** | **0.501** |
| Digital RLI, weighted | Environment | -0.173* | -0.300 | -0.042 | 0.501 |
| Digital RLI, weighted | Migration | -0.136 | -0.276 | 0.036 | 0.501 |
| Digital RLI, weighted | Trade | -0.095 | -0.200 | 0.118 | 0.501 |
| Digital Naive Linguistic Diversity (q = 2) (log) | Development | 0.024 | -0.368 | 0.220 | 0.109 |
| Digital Naive Linguistic Diversity (q = 2) (log) | Digitalization | 0.05 | -0.171 | 0.357 | 0.109 |
| Digital Naive Linguistic Diversity (q = 2) (log) | Environment | -0.186 | -0.502 | 0.077 | 0.109 |
| Digital Naive Linguistic Diversity (q = 2) (log) | Migration | -0.093 | -0.257 | 0.149 | 0.109 |
| Digital Naive Linguistic Diversity (q = 2) (log) | Trade | 0.243 | -0.318 | 0.440 | 0.109 |

**Table S5.** provides PLS-SEM results for digital outcome variables, reporting standardized path coefficients ($\beta$), 95% bootstrap confidence intervals, and $R^2$ values. Significant effects of digitalization are highlighted (boldface).

| Outcome | Predictor | Beta | 2.5%CI | 97.5%CI | R2 |
| --- | --- | --- | --- | --- | --- |
| ND_phyl_q_0 | Development | -0.462** | -0.637 | -0.185 | 0.415 |
| **ND_phyl_q_0** | **Digitalization** | **0.535***** | **0.264** | **0.771** | **0.415** |
| ND_phyl_q_0 | Environment | -0.151 | -0.298 | 0.297 | 0.415 |
| ND_phyl_q_0 | Migration | -0.265* | -0.399 | -0.130 | 0.415 |
| ND_phyl_q_0 | Trade | -0.057 | -0.306 | 0.168 | 0.415 |
| ND_phyl_q_1 | Development | -0.381** | -0.593 | -0.159 | 0.267 |
| ND_phyl_q_1 | Digitalization | -0.013 | -0.196 | 0.203 | 0.267 |
| ND_phyl_q_1 | Environment | 0.119 | -0.110 | 0.301 | 0.267 |
| ND_phyl_q_1 | Migration | -0.199** | -0.333 | -0.068 | 0.267 |
| ND_phyl_q_1 | Trade | -0.167 | -0.280 | 0.105 | 0.267 |
| ND_phyl_q_2 | Development | -0.362** | -0.581 | -0.143 | 0.292 |
| ND_phyl_q_2 | Digitalization | -0.083 | -0.279 | 0.131 | 0.292 |
| ND_phyl_q_2 | Environment | 0.156 | -0.144 | 0.324 | 0.292 |
| ND_phyl_q_2 | Migration | -0.186* | -0.322 | -0.063 | 0.292 |
| ND_phyl_q_2 | Trade | -0.163 | -0.280 | 0.077 | 0.292 |
| D_phyl_q_0 | Development | -0.279 | -0.483 | 0.063 | 0.537 |
| **D_phyl_q_0** | **Digitalization** | **0.623***** | **0.337** | **0.911** | **0.537** |
| D_phyl_q_0 | Environment | -0.285** | -0.411 | -0.143 | 0.537 |
| D_phyl_q_0 | Migration | -0.182 | -0.351 | 0.229 | 0.537 |
| D_phyl_q_0 | Trade | -0.144 | -0.248 | 0.187 | 0.537 |
| D_phyl_q_1 | Development | 0.053 | -0.311 | 0.271 | 0.142 |
| D_phyl_q_1 | Digitalization | -0.143 | -0.335 | 0.138 | 0.142 |
| D_phyl_q_1 | Environment | -0.329** | -0.527 | -0.183 | 0.142 |
| D_phyl_q_1 | Migration | 0.037 | -0.263 | 0.144 | 0.142 |
| D_phyl_q_1 | Trade | -0.184 | -0.322 | 0.472 | 0.142 |
| D_phyl_q_2 | Development | 0.098 | -0.283 | 0.297 | 0.172 |
| D_phyl_q_2 | Digitalization | -0.067 | -0.224 | 0.197 | 0.172 |
| D_phyl_q_2 | Environment | -0.339** | -0.518 | -0.201 | 0.172 |
| D_phyl_q_2 | Migration | 0.076 | -0.258 | 0.166 | 0.172 |
| D_phyl_q_2 | Trade | -0.183 | -0.317 | 0.422 | 0.172 |

**Table S6.** provides PLS-SEM results using phylogenetically controlled measures of linguistic diversity under non-digital and digital model specifications. The table reports standardized path coefficients ($\beta$), 95% bootstrap confidence intervals, and $R^2$ values. Significant effects of digitalization are highlighted (boldface).

| **Outcome variable** | **AIC (OLS)** | **AIC (SAR-E)** | **$R^2$ (OLS)** | **Pseudo-$R^2$ (SAR-E)** | $\lambda$ | **SE ($\lambda$)** |
|---|---|---|---|---|---|---|
| Non-Digital Naive Linguistic Diversity (q = 0) (log) | 339.359 | 332.923 | 0.668 | 0.690 | 0.316 | 0.092 |
| Non-Digital Naive Linguistic Diversity (q = 1) (log) | 431.401 | 419.388 | 0.458 | 0.506 | 0.412 | 0.083 |
| Non-Digital Naive Linguistic Diversity (q = 2) (log) | 427.728 | 408.686 | 0.446 | 0.540 | 0.465 | 0.078 |
| Non-Digital Phylogenetic Linguistic Diversity (q = 0) (log) | 334.298 | 323.760 | 0.677 | 0.710 | 0.418 | 0.083 |
| Non-Digital Phylogenetic Linguistic Diversity (q = 1) (log) | 453.960 | 429.336 | 0.372 | 0.492 | 0.524 | 0.072 |
| Non-Digital Phylogenetic Linguistic Diversity (q = 2) (log) | 450.104 | 423.693 | 0.385 | 0.510 | 0.539 | 0.070 |
| Digital Naive Linguistic Diversity (q = 2) (log) | 476.390 | 428.316 | 0.289 | 0.509 | 0.611 | 0.062 |
| Digital Phylogenetic Linguistic Diversity (q = 2) (log) | 487.570 | 434.779 | 0.244 | 0.494 | 0.625 | 0.060 |
| Digital RLI, weighted | 386.416 | 359.635 | 0.569 | 0.655 | 0.522 | 0.072 |
| Digital RLI | 330.794 | 326.638 | 0.683 | 0.701 | 0.324 | 0.092 |
| Non-Digital RLI (global) | 355.843 | 353.261 | 0.636 | 0.650 | 0.273 | 0.096 |
| Non-Digital RLI (global), weighted | 455.407 | 444.808 | 0.367 | 0.427 | 0.372 | 0.087 |
| Non-Digital RLI (local) | 428.177 | 429.524 | 0.456 | 0.459 | 0.097 | 0.108 |
| Non-Digital RLI (local), weighted | 478.612 | 468.066 | 0.280 | 0.351 | 0.399 | 0.085 |

**Table S7.** This table depicts the evaluation metrics of the SAR-E models fitted for each outcome variable. AIC (OLS) measures the model fit of the corresponding OLS model, such that a lower value indicates a better fit. If AIC (SAR-E) is lower than AIC (OLS), this indicates that accounting for spatial autocorrelation improves the model. A pseudo-$R^2$ was calculated for the SAR-E as one minus the ratio between the variance of the residuals to capture the proportion of variance explained by the model, making it analogous to the actual $R^2$ of the OLS. The value for $\lambda$, the spatial autocorrelation coefficient of the errors, indicates how much unseen spatially structured factors are contributing to the spatial dependence of the errors.

| **Outcome Variable** | **Standardized β-coefficients** | **SE** | **P-value** |
| --- | ---: | ---: | ---: |
| **Non-Digital Naive Linguistic Diversity (q = 0) (log)** | **0.233** | **0.097** | **0.016*** |
| Non-Digital Naive Linguistic Diversity (q = 1) (log) | 0.165 | 0.123 | 0.180 |
| Non-Digital Naive Linguistic Diversity (q = 2) (log) | 0.161 | 0.119 | 0.175 |
| Non-Digital Phylogenetic Linguistic Diversity (q = 0) (log) | 0.172 | 0.094 | 0.068 |
| Non-Digital Phylogenetic Linguistic Diversity (q = 1) (log) | 0.057 | 0.125 | 0.648 |
| Non-Digital Phylogenetic Linguistic Diversity (q = 2) (log) | 0.089 | 0.122 | 0.469 |
| Digital Naive Linguistic Diversity (q = 2) (log) | 0.164 | 0.122 | 0.179 |
| Digital Phylogenetic Linguistic Diversity (q = 2) (log) | 0.223 | 0.124 | 0.072 |
| Digital RLI, weighted | 0.098 | 0.103 | 0.342 |
| Digital RLI | -0.103 | 0.095 | 0.283 |
| Non-Digital RLI (global) | -0.156 | 0.103 | 0.131 |
| Non-Digital RLI (global), weighted | -0.099 | 0.132 | 0.453 |
| **Non-Digital RLI (local)** | **-0.286** | **0.127** | **0.024*** |
| Non-Digital RLI (local), weighted | -0.019 | 0.141 | 0.892 |

**Table S8.** This table displays the estimated relationship between Digitalization and the respective outcome variables from each SAR-E model. $\beta$-coefficients estimate the change in the outcome variable in units of standard deviations is associated with one standard deviation change in digitalization across countries. SE is the standard error and constitutes the margin of error in the estimated $\beta$ , and the p-value the statistical significance. Statistically significant associations at an alpha level of 5% are marked in bold.

| Continent | JSD (total) | JSD (mean) | JSD (SD) | Digitalization index (mean) | Digitalization index (SD) |
|---|---|---|---|---|---|
| Africa | 0.976 | 0.975 | 0.0311 | 0.392 | 0.139 |
| Asia | 0.815 | 0.792 | 0.197 | 0.632 | 0.168 |
| Europe | 0.632 | 0.604 | 0.189 | 0.753 | 0.100 |
| North America | 0.645 | 0.574 | 0.301 | 0.552 | 0.145 |
| Oceania | 0.845 | 0.815 | 0.235 | 0.437 | 0.212 |
| South America | 0.552 | 0.487 | 0.271 | 0.638 | 0.136 |
| Global | 0.798 | 0.757 | 0.251 | 0.571 | 0.199 |

**Table S9.** A table summarizing the distance between the relative abundance distributions of languages across the digital and non-digital domains, bounded between 0 and 1, with 0 indicating that the distributions are identical, and 1 that they share no languages. The JSD (total) column indicates the cross-domain distance between the joint distributions of all countries belonging to that continent, while the JSD (mean) column is the arithmetical average of the cross-domain distance for each country. The digitalization index column denotes the arithmetical mean of the digitalization indices across all countries belonging to a given continent.

| **Variable of interest (Predictor/ exogenous/ independent variable):** | | |
| --- | --- | --- |
| **Variable** | **Indicator constructed by** | |
| Digitalization<br>(observed variable) | Digitalization Index<br>- E-Government Development Index (UN DESA)<br>- E-Participation Index (UN DESA)<br>- GovTech Maturity Index (World Bank)<br>- ICT Development Index (ITU)<br>- Inclusive Internet Index (The Economist Impact; Meta)<br>- Mobile Connectivity Index (GSMA)<br>- Network Readiness Index (Portulans Institute) | |
| **Covariates (Predictor/ exogenous/ independent variables):** | | |
| **Construct** | **Indicators/ Manifest variable** | **Source** |
| Development (reflective latent variable) | Average Schooling | World Bank (WDI) |
| | Population Density † | World Bank (WDI) |
| | Rural Access Index | SDG Transformation Center |
| | Urbanization Rate* | World Bank (WDI) |
| Environment (formative latent variable) | Forest Density | World Bank (WDI) |
| | Mean Temperature | WorldBank Climate Change Knowledge Portal |
| | Precipitation † | WorldBank Climate Change Knowledge Portal |
| | Topographic Variability † | Lenzner et al., 2026 |
| Migration (formative latent variable) | Migration Entropy | UN DESA |
| | Migration Inbound Rate* | UN DESA |
| | Migration Outbound* Rate | UN DESA |
| Trade (formative latent | Trade Export Share* | UN Comtrade (UNSD) |
| variable) | Trade Import Share* | — |
| **Outcome Variables (endogenous/ dependent variables):** | | |
| **Construct** | **Measurement/ Manifest variable** | **Source** |
| Non-Digital Naive Linguistic Diversity ($q = 0$) † | Linguistic Richness | GlobLingDiv |
| Non-Digital Naive Linguistic Diversity ($q = 1$) † | Exponent Shannon Entropy | GlobLingDiv (Zeh et al., 2026) |
| Non-Digital Naive Linguistic Diversity ($q = 2$) † | Inverse Simpson | GlobLingDiv (Zeh et al., 2026) |
| Digital Naive Linguistic Diversity ($q = 2$) † | Inverse Simpson | WikiLingDiv (Essfors & Baumann, 2026) |
| Non-Digital Phylogenetic Linguistic Diversity ($q = 0$) † | Linguistic Richness weighted by phylogenetic distance | GlobLingDiv (Zeh et al., 2026); Glottolog (Hammarström et al., 2025) |
| Non-Digital Phylogenetic Linguistic Diversity ($q = 1$) † | Exponent Shannon Entropy weighted by phylogenetic distance | GlobLingDiv (Zeh et al., 2026); Glottolog (Hammarström et al., 2025) |
| Non-Digital Phylogenetic Linguistic Diversity ($q = 2$) † | Inverse Simpson weighted by phylogenetic distance | GlobLingDiv (Zeh et al., 2026); Glottolog (Hammarström et al., 2025) |
| Digital Phylogenetic Linguistic Diversity ($q = 2$) † | Inverse Simpson weighted by phylogenetic distance | WikiLingDiv (Essfors & Baumann, 2026) |
| Non-Digital RLI (global) † | Red List Index based on global EGIDS scores for the languages | Ethnologue (Eberhard et al., 2022) |
| Non-Digital RLI (global), weighted † | Red List Index based on global EGIDS scores for the languages | Ethnologue (Eberhard et al., 2022) |
| Non-Digital RLI (local) † | Red List Index based on local EGIDS scores for the languages | Ethnologue (Eberhard et al., 2022) |
| Non-Digital RLI (local), weighted † | Red List Index based on local EGIDS scores for the languages weighted by speaker numbers | Ethnologue (Eberhard et al., 2022), GlobLingDiv (Zeh et al., 2026) |
| Digital RLI † | Red List Index based on DLS | Ethnologue (Eberhard et al., 2023) |
| | Scores | |
| Digital RLI, weighted † | Red List Index based on DLS Scores at country level weighted by speaker numbers | Ethnologue (Eberhard et al., 2023), GlobLingDiv (Zeh et al., 2026) |

**Table S10**. This table shows all the variables used in the analysis. In general, SEM models can reveal relationships between dependent and independent variables. These variables may be latent variables. Latent variables cannot be observed directly; rather, they are theoretical constructs that are measured or described through indicators.

* Share and rate indicators were computed from the listed sources as follows: Forest share = forest area ÷ total land area; Migration outbound rate = number of emigrants ÷ total population; Migration inbound rate = number of immigrants ÷ total population; Trade export share = exports ÷ GDP; Trade import share = imports ÷ GDP.

† indicates log-transformed indicators due to extreme right-skew; mean temperature was transformed using inverse hyperbolic sine (asinh).

# Figures

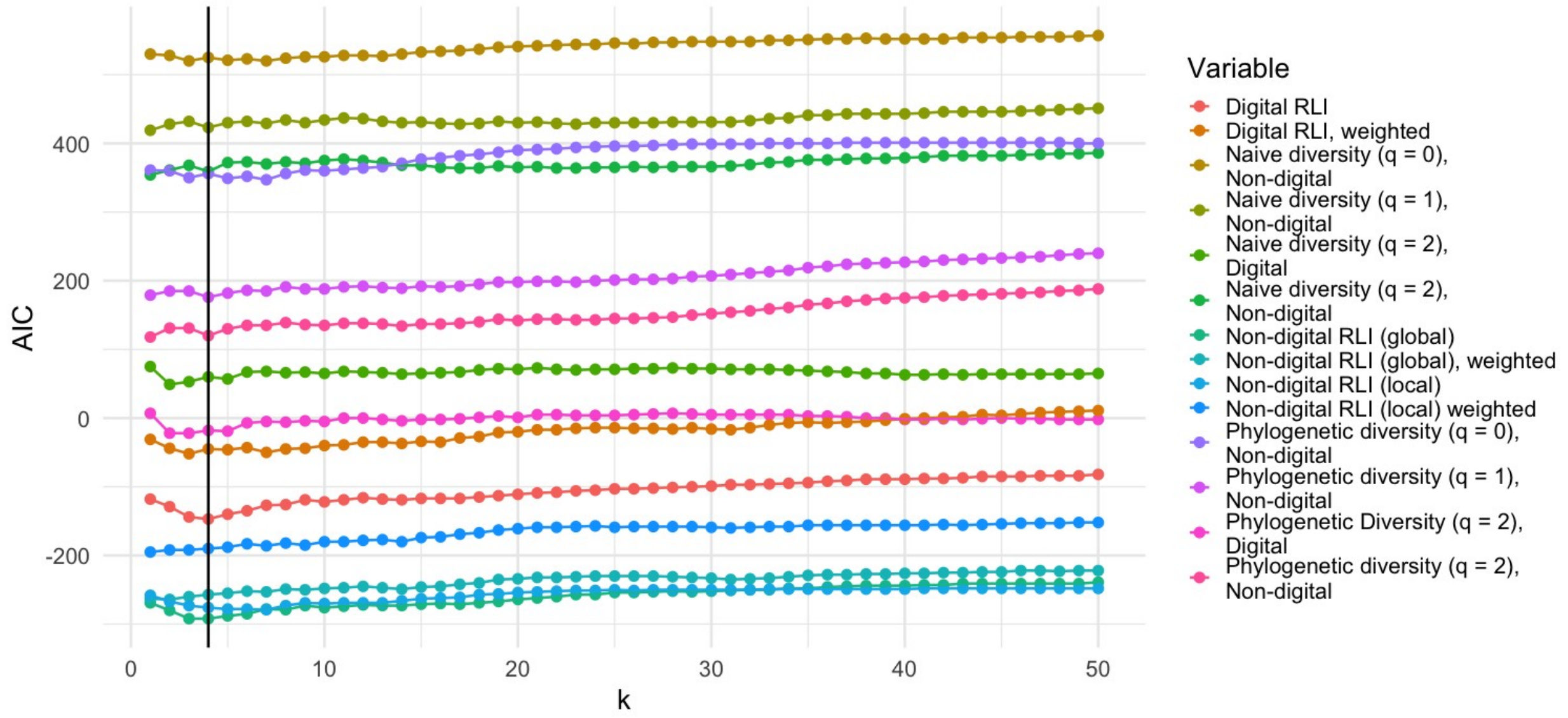

**Fig S1.** The plot shows the AIC of OLS-regression models regressing each outcome variable on its spatial lag for increasing k, the number of nearest neighbors considered for generating the spatial weight matrix. The optimal value of k was selected as that which minimizes the average AIC across all models, here $k = 4$.

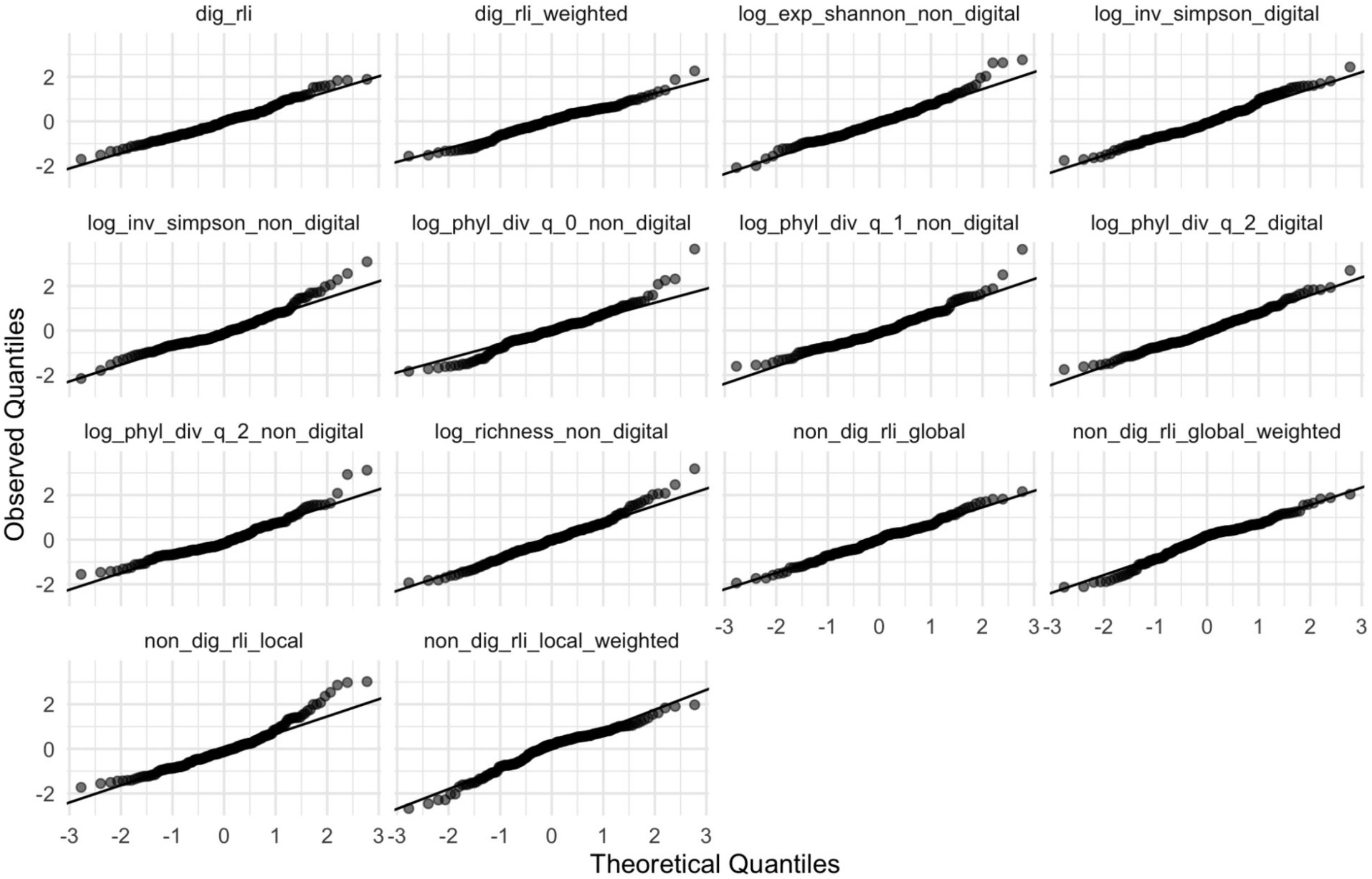

**Fig S2.** Resulting Q–Q plots of all SAR-E models using covariates with low VIF. Each panel corresponds to one outcome variable pertaining to linguistic diversity or linguistic stability. Each point in the panel corresponds to the residual of a datapoint in the regression model, with its observed distributions of quantiles on the y-axis, and the expected normal distribution of quantiles under assumption of a normal distribution. The black slope is the identity line. Since the residuals of all models approximately fall on the identity line, the residuals are approximately normally distributed, indicating a good fit.

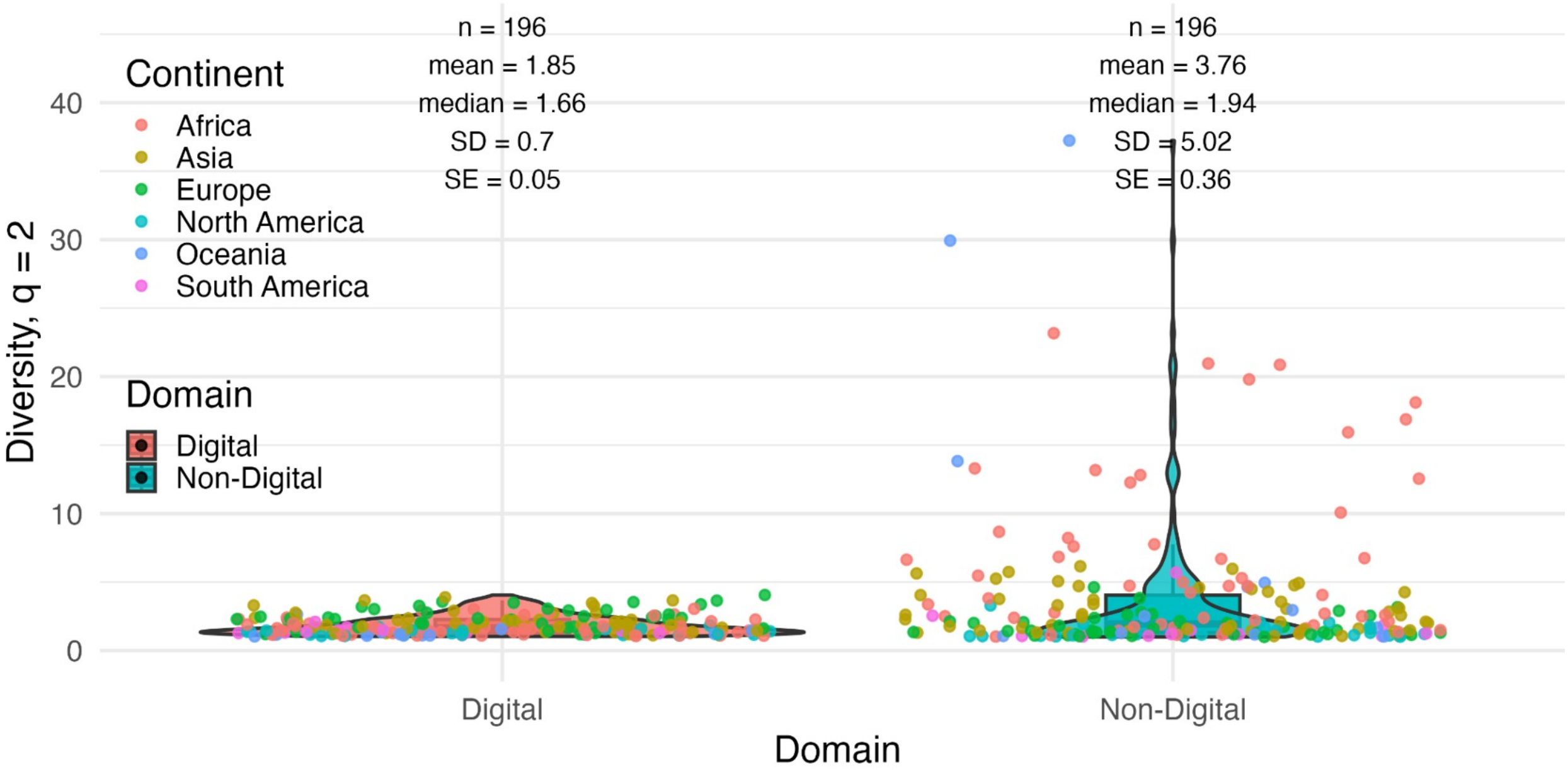

**Fig. S3.** Distribution of digital and non-digital diversity, measured as the effective number of languages for $q = 2$ (y-axis). Each point corresponds to a country and is coloured according to its geographical continent. The distribution of points on the x-axis is random.

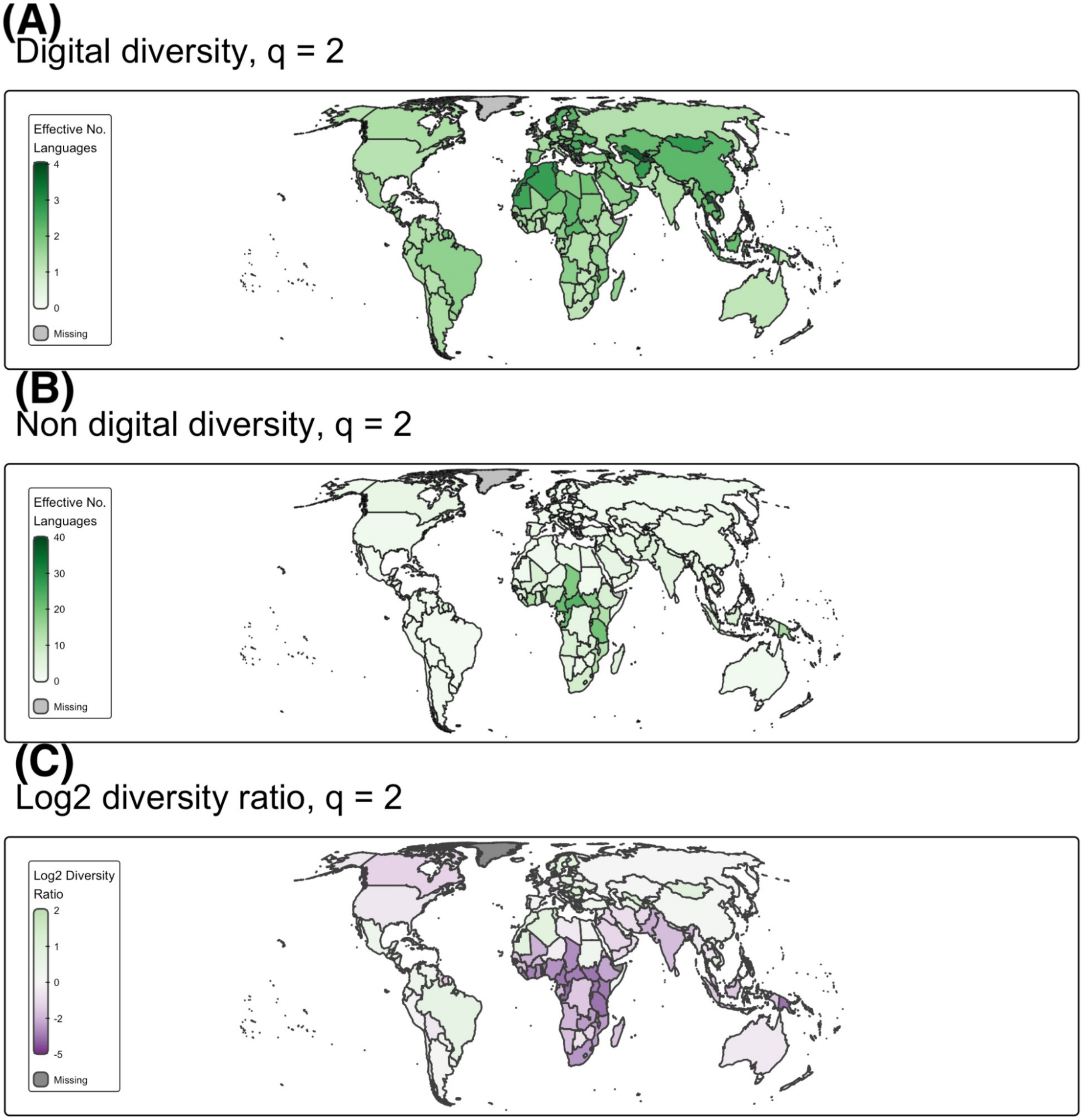

**Fig. S4.** Geographical distribution of **(A)** digital and **(B),** non-digital diversity. A darker colour indicates the presence of many languages that are evenly distributed. The measure punishes the presence of very dominant languages. **(C)** displays the geographical distribution of the ratio between the digital and non-digital diversity, log transformed with the base 2 such that a value of +1 (green) indicates that the digital linguistic diversity is twice as high as the non-digital, while purple colour indicates that the non-digital domain is more linguistically diverse.

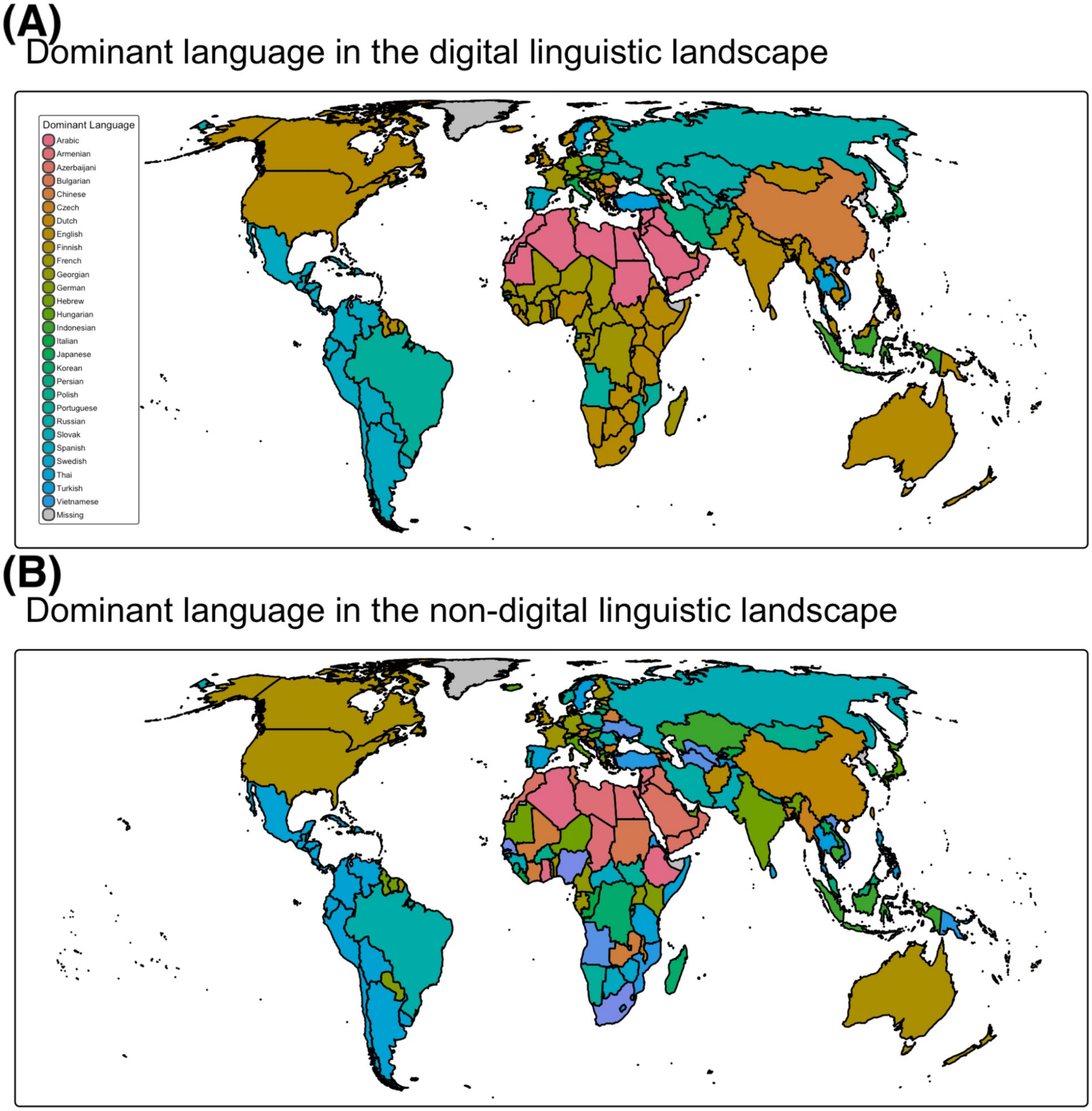

**Fig. S5.** Two maps showing the dominant language of each country in **(A)** the digital space, and **(B),** the non-digital. Each colour corresponds to one language. Note that **(B)** contains no legend due to an excessive number of categories.

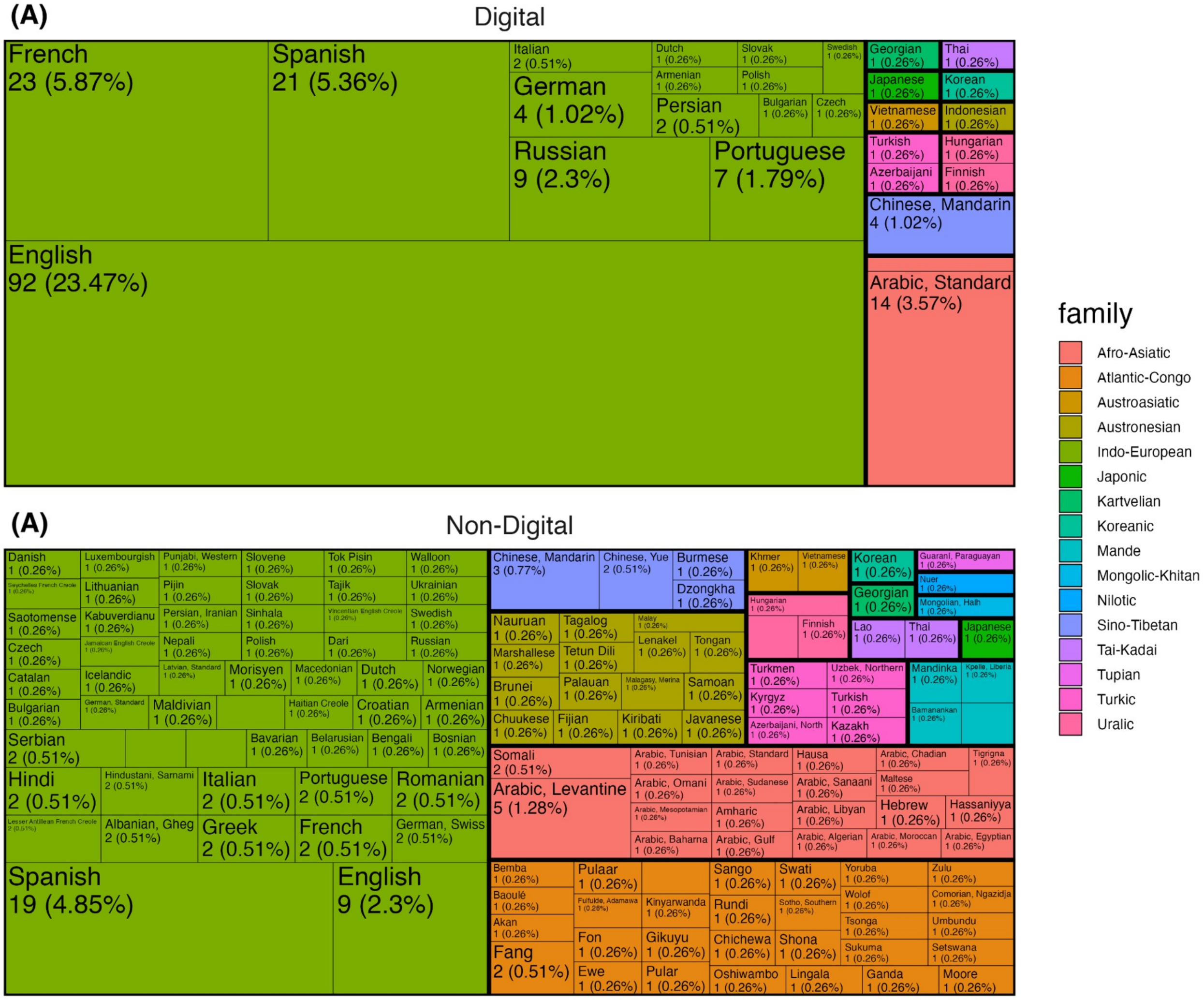

**Fig. S6.** Treemaps showing the absolute and relative number of countries where a given language is dominant in **(A)** the digital space, and **(B),** the non-digital. Each colour corresponds to one language. Languages are coloured according to the top-level family in Glottolog.

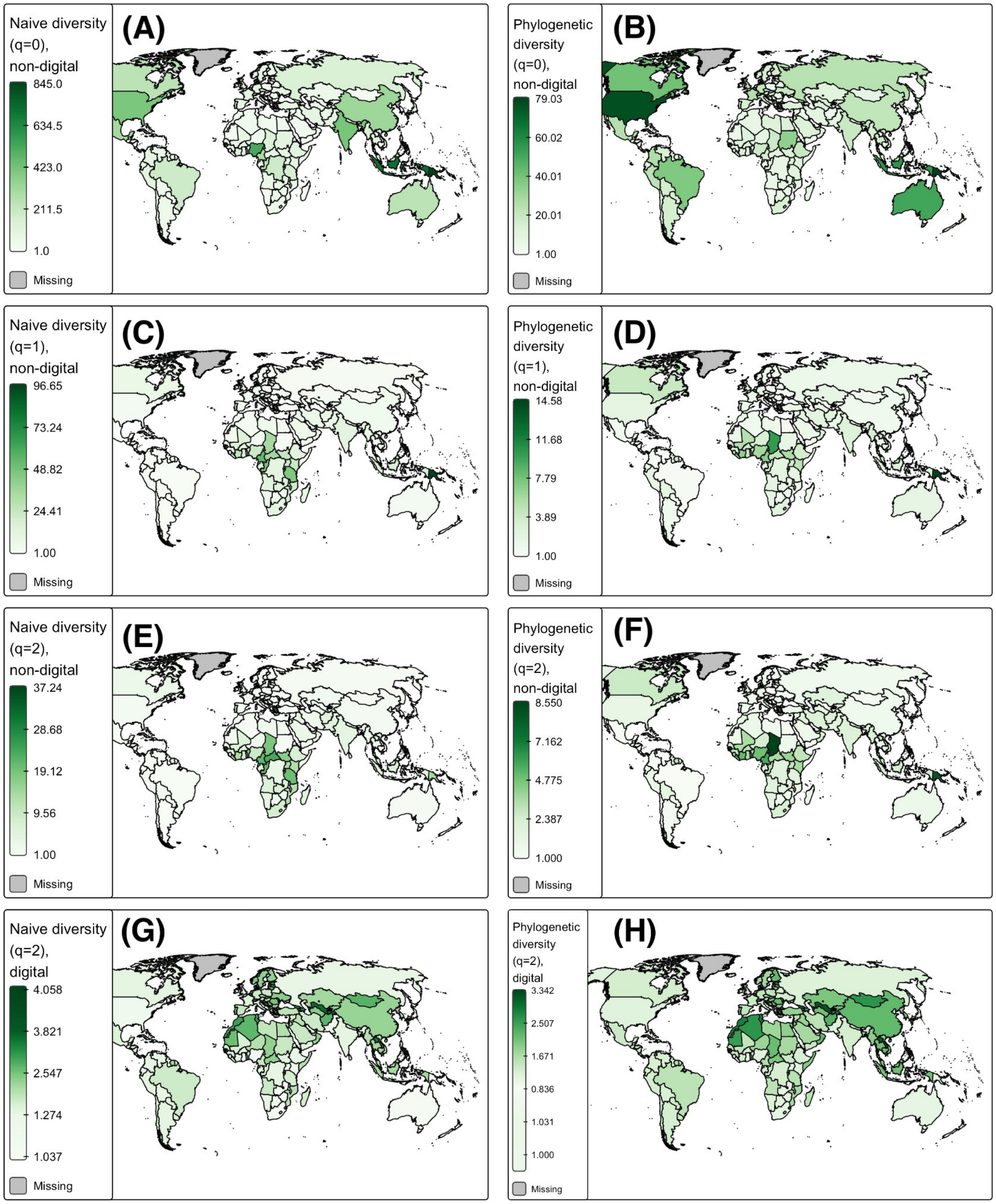

**Fig S7.** Maps displaying the geographical distribution of linguistic diversity according to the Leinster-cobbold assuming that all language are completely dissimilar for q = {1, 2, 3}, digital and (**A, C, E, G**), and accounting for phylogenetic relatedness (**B, D, G, H**).

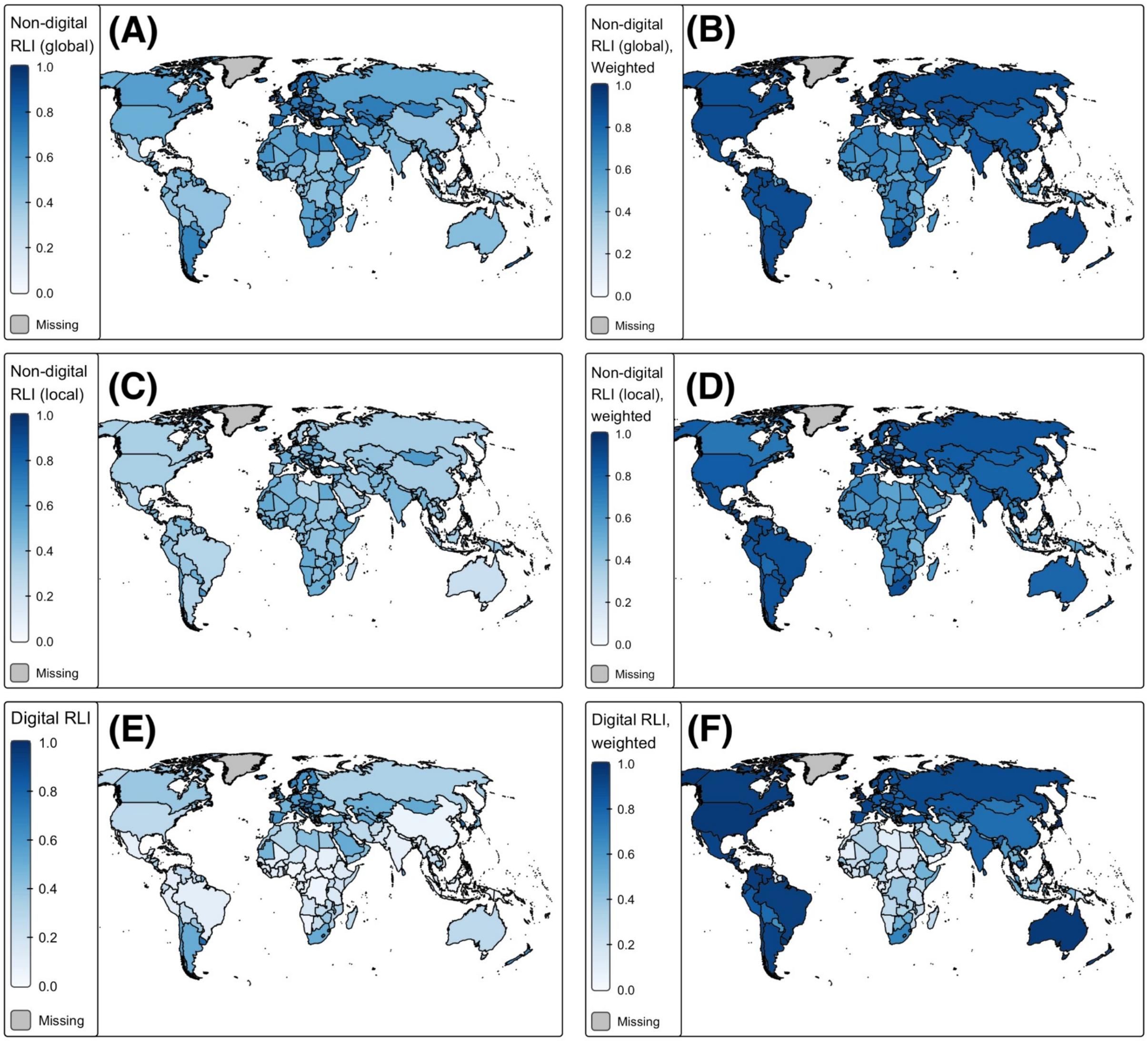

**Fig S8.** Maps showing the geographical distribution of indices of linguistic stability. **(A), (B), (C)**, and **(D)** show non-digital endangerment based on EGIDS-score. **(A)** and **(C)** are unweighted, giving all languages the same weighting; a value of 1 indicates that all languages are assigned the lowest degree of endangerment. **(B)** and **(D)** are weighted by the number of native speakers, such that countries with widely spoken endangered languages will exhibit lower values. **(E)** and **(F)** are based on the digital support instead of EGIDS, such that a value of 1 indicates that all languages enjoy the highest possible digital support. **(F)** is weighted by the number of native speakers.

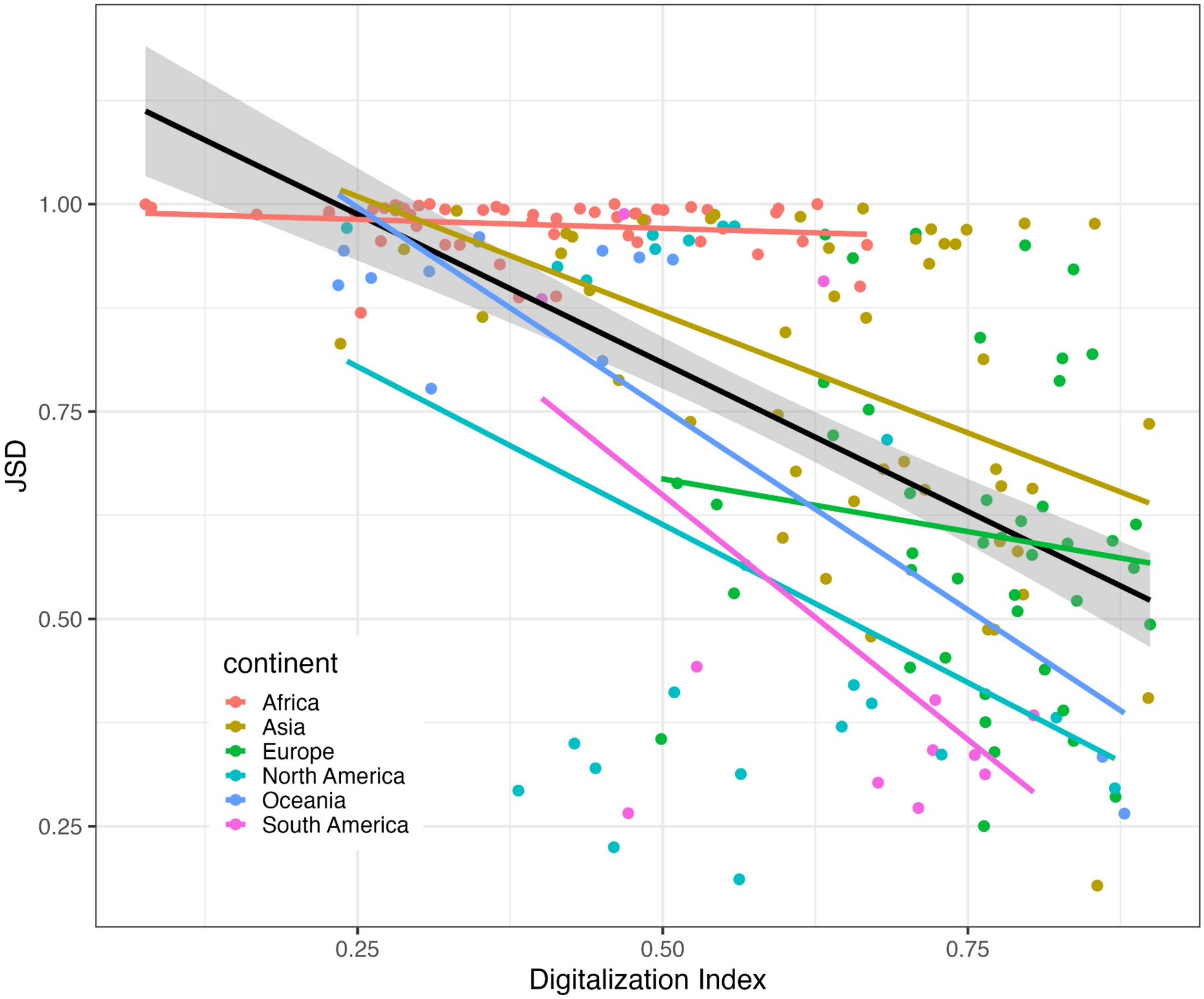

**Fig S9.** A scatterplot displaying the relationship between the digital language divide (JSD), i.e., the dissimilarity of the digital and non-digital language distribution in a given country, and the degree of digitalization. Each point corresponds to a country, coloured according to its geographical continent. The coloured slopes correspond to the estimated linear relationship between the variables within each continent, while the black slope corresponds to the estimate for all datapoints.

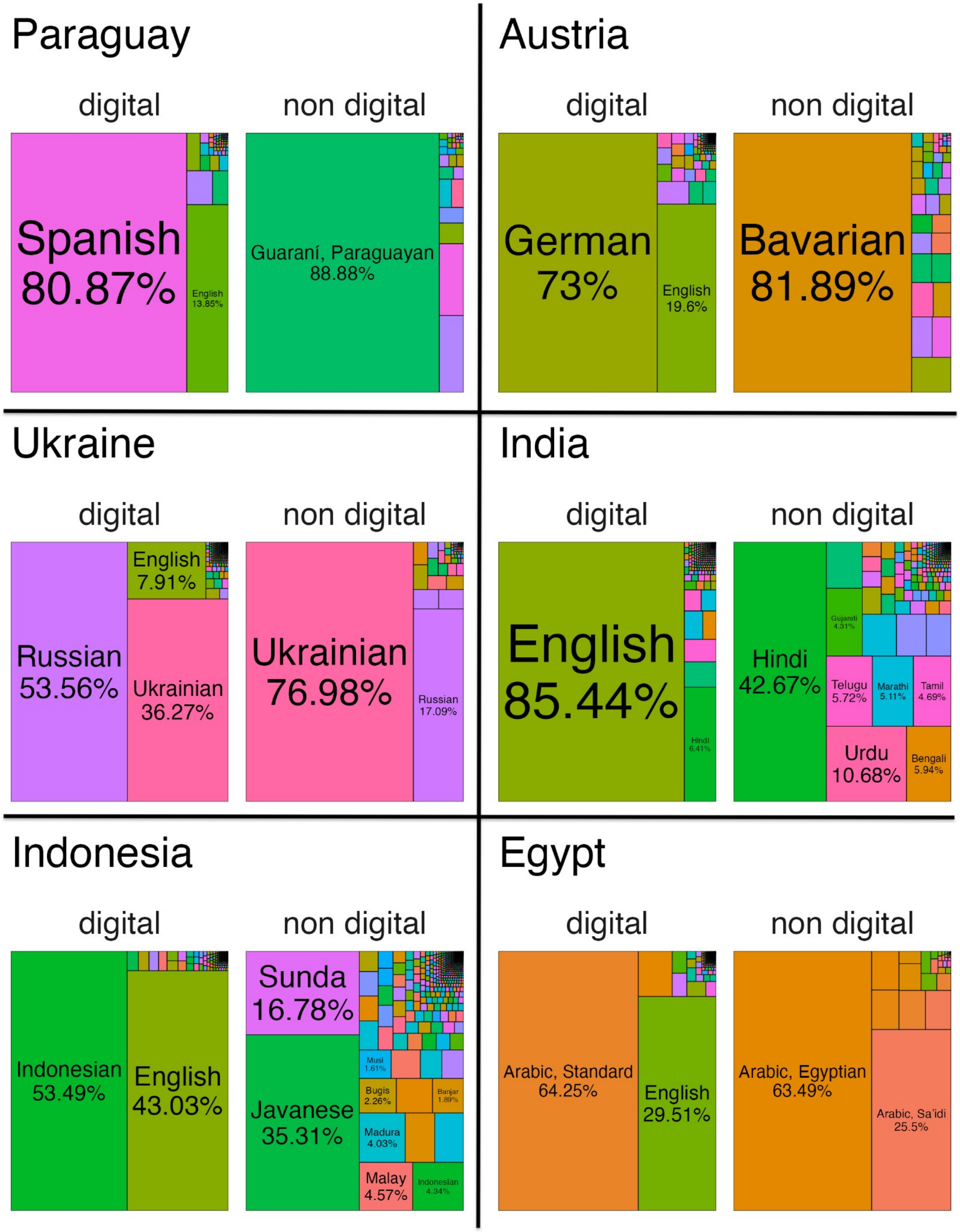

**Fig S10.** Treemaps depicting the digital and non-digital linguistic landscapes of 6 countries with pronounced diglossia. The area of each rectangle corresponds to the language’s relative abundance in the domain.